\documentclass{article} %
\usepackage{preprint_style,times}
\usepackage{hyperref}
\usepackage{booktabs}
\usepackage{threeparttable}
\usepackage{tai}

\usepackage{hyperref}
\usepackage{url}

\title{Adaptive Supervision Helps Tiny Recursive Models Learn Better}

\author{\textbf{Zhe Wang}$^{1}$ \quad \textbf{Siqi Liu}$^{2}$ \quad \textbf{Linyi Li}$^{1}$ \\
$^{1}$Simon Fraser University \quad $^{2}$RBC Borealis}

\usepackage{float}
\usepackage{tabularx}

\ppfinalcopy
\begin{document}

\maketitle

\begin{abstract}
Tiny recursive models~(TRMs), as a class of latent depth-recursive models, demonstrate powerful reasoning capabilities and provide promising avenues for scaling reasoning capabilities in limited model size.
Despite remarkable progress, training recursive models faces challenges in how supervision is applied across thinking steps. Supervising only the final output provides sparse learning signals, while TRMs address this by applying full supervision at every thinking step. 
However, at early thinking steps, full supervision can be noisy since the model may need more steps to derive a complete solution.
Building on this intuition, we introduce \sysname, a simple yet powerful training method for TRMs with Adaptive Supervision.
The core idea is to use the outcome of each thinking step to partition the training signals into focus and non-focus sets.
We analyze \sysname through gradient and loss landscape diagnostics, and show that it reduces supervision noise and leads to faster convergence.
Despite its simplicity, \sysname delivers substantial gains in both training speed and final performance: on Sudoku-Extreme, it achieves a 7.9-point accuracy gain (11.3\% relative) and speeds up training by up to 1.79$\times$; on Maze-Hard, \sysname enables flip and rotation augmentation, improving final accuracy by 6.3 points over an already strong baseline; and on ARC-AGI-1, it achieves up to 1.51$\times$ speedup.
\end{abstract}

\section{Introduction}
\label{sec:intro}

Recent work on Hierarchical Reasoning Models (HRMs)~\citep{wang2025hierarchicalreasoningmodel} and Tiny Recursive Models (TRMs)~\citep{jolicoeurmartineau2025morerecursivereasoningtiny}, which we refer to collectively as \emph{Latent Recursive Reasoning Models (LRRMs)}, has demonstrated that small recursive models can achieve strong
performance on challenging reasoning benchmarks, including Sudoku-Extreme~\citep{wang2025hierarchicalreasoningmodel}, ARC-AGI-1~\citep{chollet2019measureintelligence}, and Maze-Hard~\citep{lehnert2024abetterplanningtransformers}, in some cases surpassing reasoning LLMs such as DeepSeek-R1, o3-mini-high, and Gemini 2.5 Pro with orders of magnitude fewer parameters. This is commonly attributed to the additional computational depth afforded by recursion: by reusing the same small set of parameters across many thinking steps, the model realizes an effective depth far beyond what its parameter count suggests. These results suggest that recursive computation and iterative refinement provide a promising alternative to conventional parameter scaling for structured reasoning. 

While iterative computation can be trained via full unrolling~\citep{dehghani2019universaltransformers} or truncated horizons~\citep{geiping2026scaling}, models like HRM and TRM isolate per-step gradients by detaching recurrent states between thinking steps~\citep{wang2025hierarchicalreasoningmodel, jolicoeurmartineau2025morerecursivereasoningtiny}. Crucially, while their gradient propagation is step-local, their supervision remains dense and uniform, applying the full target at every intermediate depth. 
For multi-step reasoning, this creates a fundamental mismatch: \emph{early states lack the context to derive full targets, forcing premature guessing and injecting noisy gradients into shared parameters}, which we call \textbf{\emph{state-supervision mismatch}}. In Sudoku, for example, some cells may be directly determined from the current partial solution, whereas others become determined only after additional cells have been resolved. Applying the full target uniformly at this step therefore supervises both components that are compatible with the current reasoning state and components whose supporting information has not yet emerged.

\begin{figure}[!t]
    \centering
    \includegraphics[width=0.85\linewidth]
    {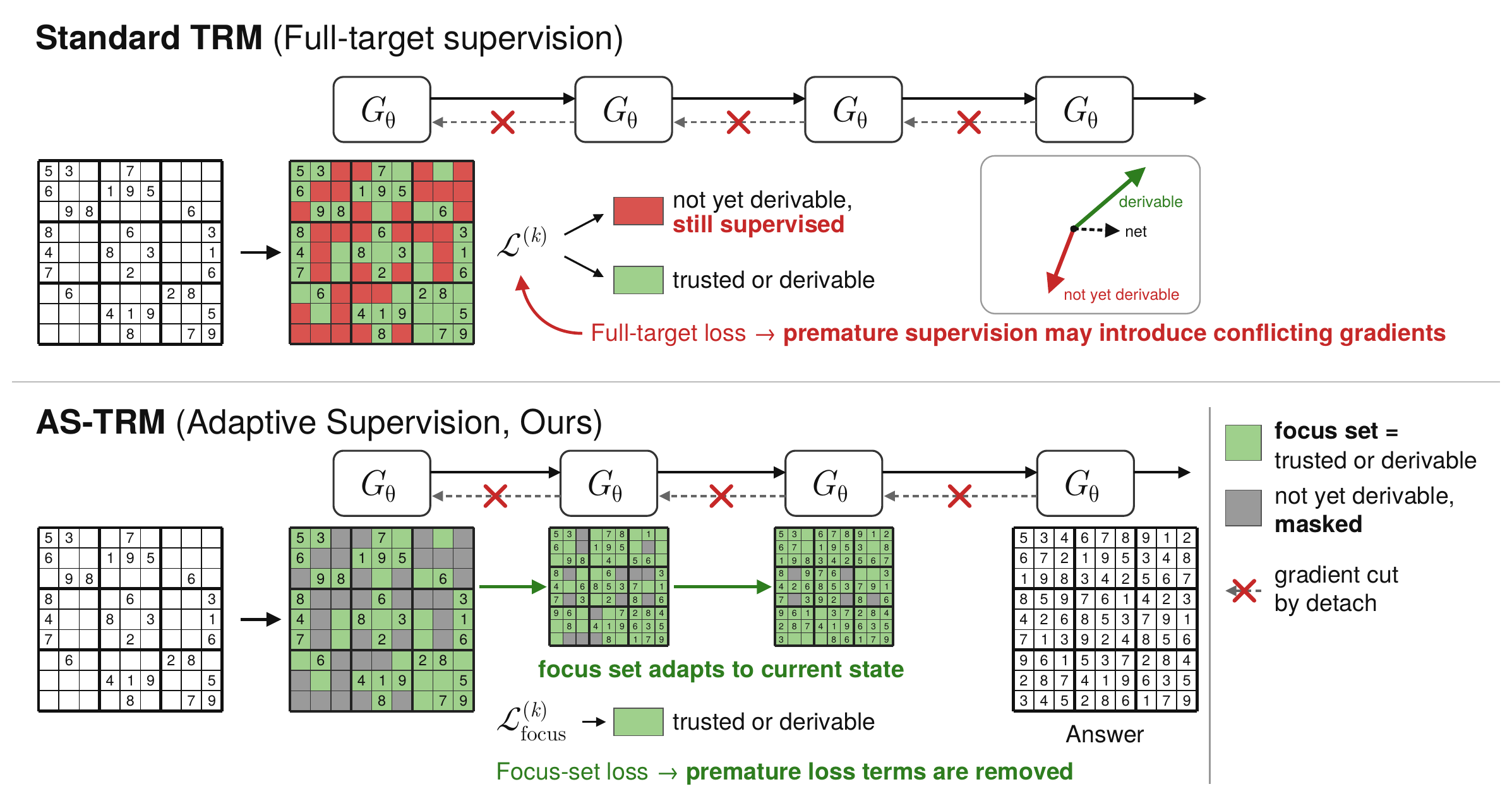}
    \caption{
    Overview of Standard TRM and \sysname.
    Top: Standard TRM supervises every cell against the full target after each thinking step \(k\).
    The loss \(\mathcal{L}^{(k)}\) therefore includes cells that are not yet derivable from the current state (red), whose gradients can conflict with those of trusted or derivable cells (green).
    Bottom: \sysname restricts the loss to a focus set of cells that are trusted or derivable at thinking step \(k\) (green) and masks the rest (gray).
    The focus set expands as reasoning progresses.
    In both methods, gradients are cut between thinking steps by detach (dashed arrows with a red cross).
    \(G_\theta\) denotes the recursive reasoning module applied at each thinking step.
    }
    \label{fig:main}
\end{figure}

Motivated by this observation, we propose \textbf{\sysname}, an \textbf{A}daptive \textbf{S}upervision
strategy for \textbf{TRM} that aligns supervision with evolving reasoning progress.
As illustrated in \Cref{fig:main}, at each thinking step we exploit
fine-grained feedback to estimate which prediction targets are currently
promising and which still require further reasoning on the model's current state. Rather than supervising
all targets uniformly, \sysname restricts the loss at each step to a
\emph{focus set} of currently derivable targets and defers the remaining
targets to later thinking steps. In this way, supervision evolves together with the recursive reasoning
process, allowing each step to focus on learning targets that match its
current reasoning capability.

In summary, our contributions are threefold:
\begin{itemize}[leftmargin=*]
    \item We identify a critical mismatch between the step-wise capacity and the complexity of the supervision target in TRMs: each intermediate loss backpropagates only through the immediately preceding thinking step, yet supervises the full targets. 
    At early steps, states lack context to derive full targets, forcing premature guessing and injecting noisy gradients into shared parameters.
    
    \item We propose \sysname, a simple-yet-effective adaptive supervision method that tailors the supervised targets to the model's reasoning progress at each thinking step.
    \sysname improves final accuracy by up to 7.9 points on Sudoku-Extreme and 6.3 points on Maze-Hard over the strongest baselines, and speeds up training by up to $1.79\times$ on Sudoku-Extreme and $1.51\times$ on ARC-AGI-1.

    \item Our empirical analysis shows that \sysname stabilizes training, stimulates genuine reasoning, smooths loss landscape, and aligns better with the canonical learning objective.
\end{itemize}

We will release our full code for reproducibility.

\section{Related Work}

\paragraph{Latent Recursive Reasoning Models.}
LRRMs have drawn substantial interest for achieving strong performance with few parameters, particularly on Sudoku-Extreme~\citep{wang2025hierarchicalreasoningmodel} and ARC-AGI-1~\citep{chollet2019measureintelligence}.
Earlier designs, such as HRM~\citep{wang2025hierarchicalreasoningmodel}, laid the foundation for latent recursive processing, which was subsequently refined by TRM~\citep{jolicoeurmartineau2025morerecursivereasoningtiny} to improve efficiency and reasoning capability.
Recent extensions improve the efficiency of this recurrent computation from different angles. Equilibrium Reasoners (EqR;~\citealp{huang2026equilibriumreasonerslearningattractors}) intervene on the input side of the recursion: randomized state initialization broadens which attractor basins are reachable during training, and noise injection perturbs the state fed into each iteration to avoid premature convergence to incorrect fixed points, together shaping the dynamics so that additional test-time iterations reliably converge to solution-aligned attractors. Deep Improvement Supervision (DIS;~\citealp{asadulaev2026latentreasoningtrmssecretly}) instead targets supervision. It casts recursive refinement as policy improvement and trains each step against an intermediate target obtained by corrupting the ground truth at a noise level fixed for that step. Because every target is tied to a step index, DIS runs a fixed number of steps and drops TRM's adaptive computation time (ACT;~\citealp{graves2017adaptivecomputationtimerecurrent}). \sysname advances this direction by making supervision adaptive: it chooses which positions to supervise at each step from the model's current prediction, and it retains ACT, enabling dynamic allocation of thinking steps; see \Cref{adx:related-recursive} for extended discussion.

\paragraph{Adaptive Supervision and Curriculum Learning.}
Adaptive supervision changes what a model is supervised on during training, rather than using a fixed set of examples and targets.
It can adapt which examples are trained on, or the targets themselves.
Curriculum learning is a classic way to adapt examples: it presents them in a meaningful order, typically from easy to hard~\citep{10.1145/1553374.1553380}.
Self-paced learning derives this order from the learner, selecting examples by the model's current loss~\citep{2997189.2997322}.
Dynamic oracles and DAgger instead adapt the target to the state reached by the model~\citep{goldberg-nivre-2013-training,ross2011reductionimitationlearningstructured}.
\sysname moves the easy-to-hard idea from training time to recursive depth, and, like these methods, makes the supervision state-dependent: at each thinking step, the supervised targets are determined by the state the model has reached, not by a fixed schedule or a step index.
Unlike them, it does not supervise a complete oracle target: it supervises only the frontier of targets derivable from trusted units, and this frontier expands as recursion proceeds.

\section{Background: Tiny Recursive Models}
\label{sec:trm}

Latent recursive reasoning models (LRRMs) reuse a small set of parameters across multiple thinking steps to refine a latent state, and achieve strong performance on puzzle benchmarks such as Sudoku-Extreme, Maze-Hard, and ARC-AGI-1 with far fewer parameters than LLMs. TRM~\citep{jolicoeurmartineau2025morerecursivereasoningtiny} is a representative instance of LRRMs, whose formulation we describe below. 
We remark that \sysname is generally applicable to LRRMs, thgouh we evaluate it on TRMs due to their simple architecture design and competitive performance.
Specifically, for a problem with $n$ output positions $u \in \{1, \dots, n\}$ (e.g., the $81$ cells of a Sudoku grid), TRM organizes iterative reasoning into two nested levels of recurrent computation across up to $N_{\mathrm{sup}}$ thinking steps (termed supervision steps in TRM).
At the higher level, TRM progressively refines an answer prediction $y \in \mathbb{R}^{n \times d}$ and a latent scratchpad $z \in \mathbb{R}^{n \times d}$, where each position holds a $d$-dimensional embedding. 
At the lower level, a shared parameter set $\theta$ updates $y$ and $z$ at different frequencies governed by inner cycles $(H, L)$ (\Cref{adx:loop}). 
Because \sysname leaves these inner dynamics and architecture untouched, we denote a single thinking step by the operator $G_{\theta}^{H, L}$:
{
\vspace{-0.2em}
\begin{equation}
    (y^{(k)}, z^{(k)}) = G_{\theta}^{H,L}\Big(x, \, \mathrm{sg}(y^{(k-1)}), \, \mathrm{sg}(z^{(k-1)})\Big), \quad k = 1, \dots, N_{\mathrm{sup}},
    \label{eq:stop-grad}
\end{equation}
\vspace{-0.2em}
}
where $x$ is the problem input and $\mathrm{sg}(\cdot)$ denotes the stop-gradient (detach) operator.

At each step $k$, TRM decodes the state $h^{(k)}:=(y^{(k)}, z^{(k)})$ into an answer prediction $\hat{y}^{(k)} = f_O(y^{(k)})$ and computes a halting logit $q^{(k)} = f_Q(y^{(k)})$, which determines whether to halt or continue based on an adaptive computation time mechanism~\citep{graves2017adaptivecomputationtimerecurrent}.
Training applies supervision at every executed step:
\begin{equation}
    \mathcal{L}^{(k)} = \ell(\hat{y}^{(k)}, y^{\star}) + \mathrm{BCE}\Big(q^{(k)}, \, \mathbf{1}[\arg\max \hat{y}^{(k)} = y^{\star}]\Big),
\end{equation}
where $y^{\star}$ is the ground-truth solution, $\mathrm{BCE}$ is the binary cross-entropy on halting prediction, and $\ell(\hat{y}^{(k)}, y^{\star}) = \sum_{u=1}^{n} \ell_u^{(k)}$ sums the per-position cross-entropy terms $\ell_u^{(k)} = \mathrm{CE}(\hat{y}_u^{(k)}, y_u^{\star})$.

\paragraph{State-supervision mismatch.}
A fundamental training-inference gap arises from combining \emph{step-local gradient updates} with \emph{dense full-target supervision}. 
While inference requires continuous multi-step reasoning across the entire trajectory, step-local detachment ($\mathrm{sg}$) isolates gradient updates to the current step $k$, preventing backpropagation through unrolled execution histories.\footnote{While one could backpropagate through the unrolled trajectory without stop-gradients, doing so underperforms the detached baseline in practice due to vanishing gradients and optimization instability (\Cref{adx:unroll}).}

Consequently, supervising the complete ground truth $y^\star$ at every intermediate step creates a structural mismatch with the model's current reasoning capacity. 
Intuitively, since $\ell$ decomposes additively across positions $u$, the target $y^\star$ can be partitioned at step $k$ into positions that are currently derivable given state $(y^{(k-1)}, z^{(k-1)})$, and positions that remain non-derivable:
\begin{equation}
    \ell(\hat{y}^{(k)}, y^{\star}) = \sum_{u \in \text{derivable}} \ell_u^{(k)} + \sum_{u \in \text{non-derivable}} \ell_u^{(k)}.
    \label{eq:mismatch-decomp}
\end{equation}
While the first term provides informative, stable gradients for positions supported by current context, the second term forces premature guessing on targets beyond the model's reasoning capacity at the current step.
This forces shared parameters $\theta$ to fit targets that require future reasoning steps, injecting noisy gradients into updates (\Cref{fig:loss-landscape}); this is the key bottleneck that motivates our \sysname.
\sysname formalizes this notion of derivability as part of the \emph{focus set} introduced in \Cref{sec:method}, which restricts supervision to positions that are either already trusted or derivable from current state.

\section{\sysname: Adaptive Supervision for Tiny Recursive Models}
\label{sec:method}

Motivated by the analysis and intuition in \Cref{sec:trm},
in this section, we propose \sysname, an adaptive supervision algorithm that dynamically selects which part of the answer should be supervised, tailored to the current reasoning state.
Note that \sysname is a plug-and-play module that requires minimal changes to model architecture or training regime.

\subsection{State-Conditioned Adaptive Supervision over Recursive Depth}

At intermediate thinking steps, the model need not be equally ready to predict every part of the final solution. Some parts are already supported by the current state, some lie just beyond what has been resolved, and others may still require additional computation. Applying the full target at every step ignores this asymmetry. Therefore, we propose the following:

\begin{tcolorbox}[colback=white, colframe=black, boxrule=0.5pt,
                  sharp corners,
                  left=6pt, right=6pt, top=6pt, bottom=6pt, breakable]
\textbf{\sysname{} Guiding Principle.}
Place supervision near the model's \emph{current reasoning frontier}
to preserve what is already supported, extend supervision to a bounded
next frontier, and defer targets that require further computation.
\end{tcolorbox}

At training iteration $t$ and thinking step $k$, the model produces a
prediction $\hat y_t^{(k)}$, whose coordinates we call \emph{positions}
(e.g., the cells of a Sudoku grid or of a maze). We partition the positions
into a \emph{focus set} $\mathrm{F}_t^{(k)}$ and a \emph{non-focus set}
$\overline{\mathrm{F}}_t^{(k)}$. The focus set contains the positions that
are currently appropriate for supervision: those that are already
trusted, together with a bounded next frontier that can be derived
and reached from the current state. Abstractly,
\begin{equation}
    \mathrm{F}_t^{(k)} = \mathrm{T}_t^{(k)} \cup \mathrm{R}_t^{(k)},
    \label{eq:focus}
\end{equation}
where $\mathrm{T}_t^{(k)} $ denotes the currently trusted part of the prediction and $\mathrm{R}_t^{(k)}$ denotes a derivable frontier. The non-focus set $\overline{\mathrm{F}}_t^{(k)}$ contains the remaining output positions.

Crucially, $\mathrm{F}_t^{(k)}$ is recomputed from the current prediction after every thinking step. The membership can therefore evolve with computational depth: a target position that is not selected for supervision at the current step may become eligible after further recursive computation. Likewise, as training progresses and the model improves, a position that is not yet eligible at iteration $t$ may become eligible at a later iteration. For example, there may exist a target position $u$, some $r>0$, and some $\Delta t>0$ such that
\[   u \in \overline{\mathrm{F}}_t^{(k)}
    \qquad\text{but}\qquad
    u \in \mathrm{F}_t^{(k+r)}
    \quad\text{or}\quad
    u \in \mathrm{F}_{t+\Delta t}^{(k)}.
\]
Thus, the effective supervision region tends to expand along both \emph{recursive depth} and \emph{training progress}.

The construction of $\mathrm{T}_t^{(k)}$ and $\mathrm{R}_t^{(k)}$ follows the natural
granularity of reasoning in each task. For Sudoku and Maze, progress is
locally decomposable: individual cells can become reliable or derivable
before the full solution is complete, so we construct the focus set at the
cell level. In Sudoku, the frontier is defined through local constraint
propagation, while in Maze it follows the currently supported shortest-path
frontier, taken along the shortest path most consistent with the current prediction rather than the single dataset label. In ARC-AGI-1, progress is less naturally decomposed over individual
output cells because the prediction is governed by a global transformation;
we therefore construct the focus set at the puzzle level, i.e., $\mathrm{F}_t^{(k)}$ then contains all positions of the selected puzzles. \Cref{tab:focus-set}
summarizes the corresponding definitions of $\mathrm{T}_t^{(k)}$ and $\mathrm{R}_t^{(k)}$ and
their main settings; full selection rules and parameter settings are given in \Cref{adx:focus}.

\subsection{Adaptive Supervision Objective}

Recall $\ell_u^{(k)}$, the per-position answer loss at output position $u$ after thinking step $k$ (\Cref{sec:trm}), and the focus set $\mathrm{F}_t^{(k)}$ from \Cref{eq:focus}; below we write $\mathrm{F}^{(k)}$ and $\overline{\mathrm{F}}^{(k)}$, dropping the training-iteration index $t$ when it is clear from context. \sysname assigns unit weight to focus positions and relative weight $\lambda\in[0,1]$ to non-focus positions:
\begin{equation}
    \mathcal{L}_{\text{\sysname}}^{(k)}
    =
    \frac{
        \sum_{u\in \mathrm{F}^{(k)}} \ell_u^{(k)}
        + \lambda \sum_{u\in \overline{\mathrm{F}}^{(k)}} \ell_u^{(k)}
    }{
        |\mathrm{F}^{(k)}| + \lambda |\overline{\mathrm{F}}^{(k)}|
    }.
    \label{eq:adaptive-loss}
\end{equation}
Thus $\lambda=0$ completely defers non-focus supervision, while $\lambda=1$ recovers dense answer supervision (for scale-invariant optimizers such as Adam). The standard TRM halting loss is added unchanged.
In experiments, we use $\lambda$ close to or equal to 0.

At each thinking step $k$, \sysname therefore (i) runs TRM computation $G_{\theta}^{H,L}$, (ii) constructs $\mathrm{F}^{(k)}$ from the detached current prediction using the rule in \Cref{tab:focus-set}, (iii) applies \Cref{eq:adaptive-loss} to the answer loss together with the unchanged halting loss, and (iv) detaches the recurrent states before step $k+1$.

\begin{table}[!t]
    \caption{
    Task-specific construction of the focus set. Full selection rules and parameter settings are given in \Cref{tab:focus-rules} (\Cref{adx:focus}).}
    \centering
    \scriptsize
    \setlength{\tabcolsep}{3.5pt}
    \vspace{-0.5em}
    \begin{tabularx}{\linewidth}{@{}l l >{\raggedright\arraybackslash\hsize=1.10\hsize}X >{\raggedright\arraybackslash\hsize=0.82\hsize}X c@{}}
    \toprule
    \textbf{Task} & \textbf{Unit} & \textbf{Trusted set $\mathrm{T}_t^{(k)}$} & \textbf{Frontier $\mathrm{R}_t^{(k)}$} & $\boldsymbol{\lambda}$ \\
    \midrule
    Sudoku-Extreme & Cell & Correct, high-confidence cells & Cells derivable by constraint propagation & 0 \\
    Maze-Hard & Cell & High-confidence shortest-path cells predicted as path & Shortest-path cells within $0.2d^\star$ layers of the trusted chains from both ends & 0 \\
    ARC-AGI-1 & Puzzle & Puzzles predicted entirely correctly & Unsolved puzzles with the lowest loss & 0.11 \\
    \bottomrule
    \end{tabularx}
    \label{tab:focus-set}
    \vspace{-1em}
\end{table}

\vspace{-0.5em}
\section{Experimental Evaluation}
\label{sec:experiment}
\vspace{-0.5em}

In this section, we evaluate \sysname on three puzzle-like tasks that involve heavy reasoning: Sudoku-Extreme~\citep{wang2025hierarchicalreasoningmodel}, Maze-Hard~\citep{wang2025hierarchicalreasoningmodel, lehnert2024abetterplanningtransformers}, and ARC-AGI-1~\citep{chollet2019measureintelligence}. Most setups and evaluation protocols follow the literature~\citep{jolicoeurmartineau2025morerecursivereasoningtiny, wang2025hierarchicalreasoningmodel}.
We first introduce the setup and tasks, then present the main results, and finally report ablations and analysis.

\subsection{Experimental Setup}
    \label{subsec:setup}
    \textbf{Training.}\quad All methods use TRM as the backbone (\Cref{sec:trm}) with up to $N_{\mathrm{sup}} = 16$ thinking steps; \sysname only changes which output positions are supervised. Hyperparameters follow TRM and, together with the method-specific settings of the baselines, are listed in \Cref{adx:exp-hparams,adx:exp-baselines}.
    We report the mean and standard deviation over multiple seeds (\Cref{adx:exp-hparams}).

    \textbf{Tasks.}\quad Sudoku-Extreme~\citep{wang2025hierarchicalreasoningmodel} has 1{,}000 training puzzles, each with 1{,}000 augmented variants, and 422{,}786 test puzzles.
    Maze-Hard~\citep{wang2025hierarchicalreasoningmodel, lehnert2024abetterplanningtransformers} has 1{,}000 training and 1{,}000 evaluation $30 \times 30$ mazes, each admitting many shortest paths of length at least 110, though the dataset labels only one (\Cref{adx:tasks}). We therefore report valid shortest path accuracy rather than exact match against the label.
    Following TRM, on ARC-AGI-1~\citep{chollet2019measureintelligence} we train on the 400 training tasks, 160 ConceptARC tasks~\citep{moskvichev2023conceptarcbenchmarkevaluatingunderstanding}, and the demonstration pairs of the 400 evaluation tasks. We report \passtwo on the evaluation test inputs and compare all methods at around 120k steps (\Cref{tab:hparams-arc}).

    \paragraph{Baselines.} We compare against self-paced learning (SPL)~\citep{2997189.2997322}, which trains on the examples the model currently finds easiest, and Deep Improvement Supervision (DIS)~\citep{asadulaev2026latentreasoningtrmssecretly}, which supervises each thinking step with a scheduled intermediate target, runs a fixed $N_{\mathrm{sup}} = 6$ steps as in its paper, and drops the halting head; details can be found in \Cref{adx:exp-baselines}.

    \paragraph{Evaluation.} Prior work reports \atmax, which always runs all $N_{\mathrm{sup}}$ thinking steps. This ignores the learned halting head, and because TRM can overwrite an already-correct answer, as observed for HRM by \citet{ren2026reasoningmodelsreasoningguessing}, \atmax fluctuates strongly during training. We therefore report \haltormax, which stops at the first step where the halting head fires or at the step budget, for both \Cref{table: main result} and \Cref{fig:speedup}. We measure speedup as $S_{\mathrm{TRM}}(a) / S_{\text{\sysname}}(a)$, where $S_m(a)$ is the first training step at which the seed-averaged curve of method $m$ reaches accuracy $a$; we report the largest value over $a$. We also report the \atmax results at \Cref{adx:ablation-max} since some of the results are carried from references, which by design use \atmax.

\subsection{Main Results}
\label{subsec:main-results}
\begin{figure}[!t]
\centering
\captionof{table}{Main results under \haltormax evaluation. Evaluation setup and analyses are discussed in \Cref{subsec:setup,subsec:main-results}.}
\label{table: main result}
\resizebox{0.85\linewidth}{!}{
{\small
\setlength{\tabcolsep}{3pt}
\renewcommand{\arraystretch}{1.22}
\begin{tabular}{l@{\hspace{0.8em}}r@{}l@{}p{2.7em}@{}r@{}l@{}p{2.7em}@{}r@{}l@{}p{2.7em}@{}r@{}l@{}p{2.7em}@{}r@{}l}
    \toprule
        & \multicolumn{8}{@{}c@{}}{Sudoku-Extreme} & & \multicolumn{2}{@{}c@{}}{\makebox[0pt]{Maze-Hard}} & & \multicolumn{2}{@{}c@{}}{\makebox[0pt]{ARC-AGI-1}} \\
    \cmidrule(lr){2-9}\cmidrule(l{-0.4em}r{-0.4em}){11-12}\cmidrule(l{-0.4em}r{-0.4em}){14-15}
        & \multicolumn{8}{@{}c@{}}{\scriptsize (exact match)} & & \multicolumn{2}{@{}c@{}}{\makebox[0pt]{\scriptsize (valid shortest path)}} & & \multicolumn{2}{@{}c@{}}{\makebox[0pt]{\scriptsize(\passtwo)}} \\
    \midrule
    $D$
        & 8 \, & / 6 & & 24 \, & / 20 & & 48 \, & / 42 & & 8 \, & / 6 & & 24 \, & / 30\textsuperscript{2} \\
    $(H, L)$, HRM (27M)
        & (1 & ,1) & & (2 & ,2) & & (3 & ,3) & & (1 & ,1) & & (2 & ,2)\textsuperscript{2} \\
    $(H, L)$, others (7M)
        & (1 & ,2) & & (2 & ,4) & & (3 & ,6) & & (1 & ,2) & & (3 & ,4) \\
    \midrule
    Direct Pred
        & 0 & .0\makebox[0pt][l]{\textsuperscript{$\star$}} & & 0 & .0\makebox[0pt][l]{\textsuperscript{$\star$}} & & 0 & .0\makebox[0pt][l]{\textsuperscript{$\star$}} & & 0 & .0\makebox[0pt][l]{\textsuperscript{$\star$}} & & 21 & .0\makebox[0pt][l]{\textsuperscript{$\star$}} \\
    HRM
        & 46 & .4\makebox[0pt][l]{\textsuperscript{$\star$}} & & 55 & .0\makebox[0pt][l]{\textsuperscript{$\star$}} & & 61 & .6\makebox[0pt][l]{\textsuperscript{$\star$}} & & 81 & .0\hspace{0.2em}{\scriptsize(4.9)} & & 40 & .3\makebox[0pt][l]{\textsuperscript{$\star$}} \\
    TRM
        & \underline{59} & \underline{.9}\hspace{0.2em}{\scriptsize(0.7)} & & \underline{69} & \underline{.7}\hspace{0.2em}{\scriptsize(1.3)} & & \underline{71} & \underline{.4}\hspace{0.2em}{\scriptsize(2.2)} & & 86 & .8\hspace{0.2em}{\scriptsize(2.7)} & & 40 & .7\hspace{0.2em}{\scriptsize(1.2)}\makebox[0pt][l]{\textsuperscript{1}} \\
    TRM + SPL
        & 59 & .5\hspace{0.2em}{\scriptsize(1.5)} & & 65 & .4\hspace{0.2em}{\scriptsize(1.7)} & & 69 & .5\hspace{0.2em}{\scriptsize(4.5)} & & \underline{86} & \underline{.9}\hspace{0.2em}{\scriptsize(1.5)} & & 38 & .1\hspace{0.2em}{\scriptsize(1.8)} \\
    DIS\textsuperscript{3}
        & 38 & .0\hspace{0.2em}{\scriptsize(1.1)} & & 64 & .8\hspace{0.2em}{\scriptsize(2.5)} & & 69 & .2\hspace{0.2em}{\scriptsize(1.6)} & & 72 & .0\hspace{0.2em}{\scriptsize(2.2)} & & \underline{41} & \underline{.3}\makebox[0pt][l]{\textsuperscript{$\star$}} \\
    \midrule
    \sysname
        & \textbf{63} & \textbf{.6}\hspace{0.2em}{\scriptsize(0.9)} & & \textbf{77} & \textbf{.6}\hspace{0.2em}{\scriptsize(1.8)} & & \textbf{78} & \textbf{.0}\hspace{0.2em}{\scriptsize(2.0)} & & \textbf{93} & \textbf{.2}\hspace{0.2em}{\scriptsize(1.9)} & & \textbf{41} & \textbf{.4}\hspace{0.2em}{\scriptsize(1.5)} \\
    $\Delta$
        & \textcolor{darkgreen}{+3} & \textcolor{darkgreen}{.7} & & \textcolor{darkgreen}{+7} & \textcolor{darkgreen}{.9} & & \textcolor{darkgreen}{+6} & \textcolor{darkgreen}{.6} & & \textcolor{darkgreen}{+6} & \textcolor{darkgreen}{.3} & & \textcolor{darkgreen}{+0} & \textcolor{darkgreen}{.1} \\
    \bottomrule
\end{tabular}}}
\par\smallskip
\begin{minipage}{\linewidth}
    \footnotesize
    \textit{Note.}
    $\Delta$ is the improvement of \sysname over best existing method in each column. Best result per column in bold, second best underlined. Small numbers in parentheses are standard deviations across seeds. Due to late-training decline for both TRM and \sysname (\Cref{fig:speedup}), we report the peak value for all methods.
    $D = H(L+1)\,n_{\text{layers}}$ is the approximate effective depth per thinking step. 
    HRM uses two 4-layer networks and all other methods a single 2-layer network, so a comparable $D$ is reached at different $(H, L)$. Parameter counts are given in the row labels. Direct Pred is a non-recursive Transformer of comparable size trained to predict the answer directly, as reported by \citet{wang2025hierarchicalreasoningmodel}. \\
    \textsuperscript{1} Our reproduction, slightly lower than reported in \citet{jolicoeurmartineau2025morerecursivereasoningtiny}. \sysname trains up to $1.51\times$ faster in the early stage (\Cref{fig:speedup}).\\
    \textsuperscript{2} On ARC-AGI-1 we follow the released configuration from \citet{jolicoeurmartineau2025morerecursivereasoningtiny}, $(H, L) = (3, 4)$ with $D = 30$. HRM is quoted at its own reported setting $(2,2)$ with $D = 24$, so this column is not depth-matched. \\
    \textsuperscript{3} Deep Improvement Supervision~\citep{asadulaev2026latentreasoningtrmssecretly}, our reproduction on Sudoku-Extreme and Maze-Hard; details in \Cref{adx:exp-dis}. \\
    \textsuperscript{$\star$} Taken from \citet{wang2025hierarchicalreasoningmodel,jolicoeurmartineau2025morerecursivereasoningtiny,asadulaev2026latentreasoningtrmssecretly} under their reported evaluation protocols and included for reference.
    
\end{minipage}
\vspace{8pt}

\centering
    \includegraphics[width=\linewidth]{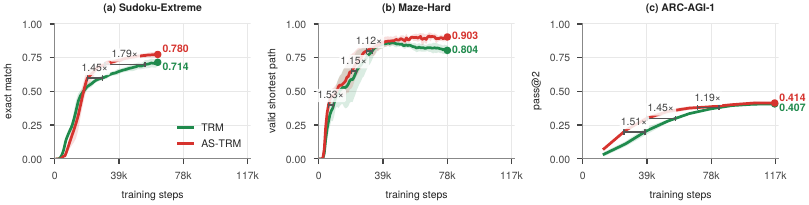}
    \vspace{-1em}
    \captionof{figure}{Training curves under \haltormax. Sudoku-Extreme uses $(H, L) = (3, 6)$. Labels at the end of each curve are final-step values, which can be lower than the peak values in \Cref{table: main result}.
    The speed-up rate is up to 1.79$\times$, 1.53$\times$, and 1.51$\times$ on Sudoku-Extreme, Maze-Hard, and ARC-AGI-1.
    }
    \label{fig:speedup}
    \vspace{-1em}
\end{figure}

Overall, \sysname improves both the final performance (\Cref{table: main result}) and training efficiency (\Cref{fig:speedup}) of TRM. We additionally compare against self-paced learning \citep{2997189.2997322} to test whether these improvements can be attributed to a generic easy-to-hard curriculum. The results of TRM + SPL show that directly applying self-paced learning to TRM does not consistently improve the original TRM baseline, indicating that generic sample-level scheduling is insufficient; and that our state-conditioned adaptive supervision that expands the frontier at a finer granularity substantially improves performance.
\sysname also outperforms DIS~\citep{asadulaev2026latentreasoningtrmssecretly}, which removes the halting head and always runs a fixed number of steps, on Sudoku-Extreme and Maze-Hard, and is on par with it on ARC-AGI-1 (\Cref{table: main result}). Rather than discarding adaptive halting, \sysname makes better use of it: the halting step grows with puzzle difficulty on Sudoku-Extreme while exact match stays higher (\Cref{adx:diag-difficulty}).

As shown in \Cref{table: main result}, \sysname improves TRM on Sudoku-Extreme at all three recursion depths and on Maze-Hard. On Sudoku-Extreme, it improves exact match by $+3.7$, $+7.9$, and $+6.6$ points across the three compute settings, and on Maze-Hard, \sysname combined with flip and rotation augmentation (\Cref{adx:ablation-maze}) improves valid shortest path accuracy by $+6.3$ points over the best baseline under the standard TRM training setup. In contrast, self-paced learning does not consistently improve over TRM, suggesting that the gains are not explained by generic easy-to-hard scheduling.
\Cref{fig:speedup} presents the training curve across the three tasks. It demonstrates that \sysname brings consistent speedups, especially in early training stages. The speed-up rate is up to 1.79$\times$, 1.53$\times$, and 1.51$\times$ on Sudoku-Extreme, Maze-Hard, and ARC-AGI-1, respectively.

\subsection{Ablations and Analysis}

We conduct systematic ablation and sensitivity studies (\Cref{adx:ablation-frontier,adx:ablation-sensitivity}), which show that the choice of the focus set matters: on Sudoku-Extreme, \sysname outperforms both a random and an inverted choice of the same size. \sysname's the gain are insensitive to the trust threshold above a certain threshold, and they shrink as non-focus targets receive more weight. We then analyze how adaptive supervision changes learning along three lines: the recursion it produces, the loss landscape, and the alignment of its gradients with the unrolled terminal gradient.

    \subsubsection{Adaptive Supervision Stimulates Genuine Reasoning}
    \label{sec:where}

\begin{figure}[!t]
      \centering
      \includegraphics[width=\linewidth]{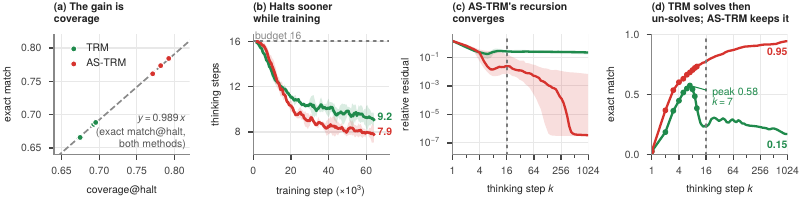}
      \caption{(a)~Exact match\haltormax against
      coverage\athalt; dashed line $y=0.989x$.
      (b)~Thinking steps per training puzzle, mean $\pm$ sd over runs.
      (c, d)~Rollout without halting on 512 Sudoku-Extreme test puzzles, far beyond the training budget of $16$ steps (dotted line): relative residual of the answer state (median and interquartile range over puzzles) and exact match. The horizontal axis is logarithmic, with unlabeled ticks at the powers of two in between. Setup in \Cref{adx:diag-residual}.}
      \label{fig:evidence}
      \end{figure}

      We find that adaptive supervision yields a recursion that keeps a correct answer and continues to improve with more iterations, whereas the recursion of TRM overwrites it.
      \Cref{fig:evidence} traces the Sudoku-Extreme gain from the metric to the recursion
      dynamics, all at $(H,L)=(2,4)$. 
      Solving a puzzle requires the model to both finish reasoning~(i.e., halt) within budget and exactly match the solution when halting.
      As a result, we decompose these two factors and name them coverage@halt and exact match\athalt:
      $$
        \underbrace{\Pr [\text{solve}]}_{\text{exact match \haltormax}} = \underbrace{\Pr[\text{halt within budget}]}_{\text{coverage@halt}} \cdot \underbrace{\Pr[\text{solve} \,|\, \text{halt within budget}]}_{\text{exact match\athalt
        }},
      $$
      In subfigure (a),  
      we find that exact match\athalt is very high for both methods (slope $0.989$), so the improvement comes from coverage\athalt, the fraction of puzzles that halt within budget: \sysname halts on more puzzles, and sooner (subfigure~(b)).

      We then disable halting and roll the recursion out for up to $1024$ steps, far beyond the training budget of $16$ (subfigures~(c) and (d)). Following Equilibrium Reasoners (EqR;~\citealp{huang2026equilibriumreasonerslearningattractors}), we track the relative residual of the answer state, $\delta_k=\frac{1}{|\mathcal{U}|}\sum_{u\in\mathcal{U}}\|y^{(k)}_u-y^{(k-1)}_u\|/\|y^{(k-1)}_u\|$, where $\mathcal{U}$ is the set of non-clue cells of a puzzle. TRM solves puzzles and then revises them away: its exact match peaks early and then falls, and its residual does not decrease.
      In contrast, the residual of \sysname keeps decreasing until more than half of the puzzles stop changing, and its exact match keeps improving past the training budget, from $0.78$ at step~16 to $0.95$ at step~1024.
      Halting also adapts to difficulty: harder puzzles get more thinking steps and \sysname is more accurate than TRM at every difficulty tier of the end-of-training checkpoints analyzed there (\Cref{fig:difficulty-halt}, \Cref{adx:diag-difficulty}). 

      \subsubsection{Adaptive Supervision Smooths the Loss Landscape}
      \label{exp:loss-landscape}

\begin{figure}[!t]
        \includegraphics[width=\linewidth]{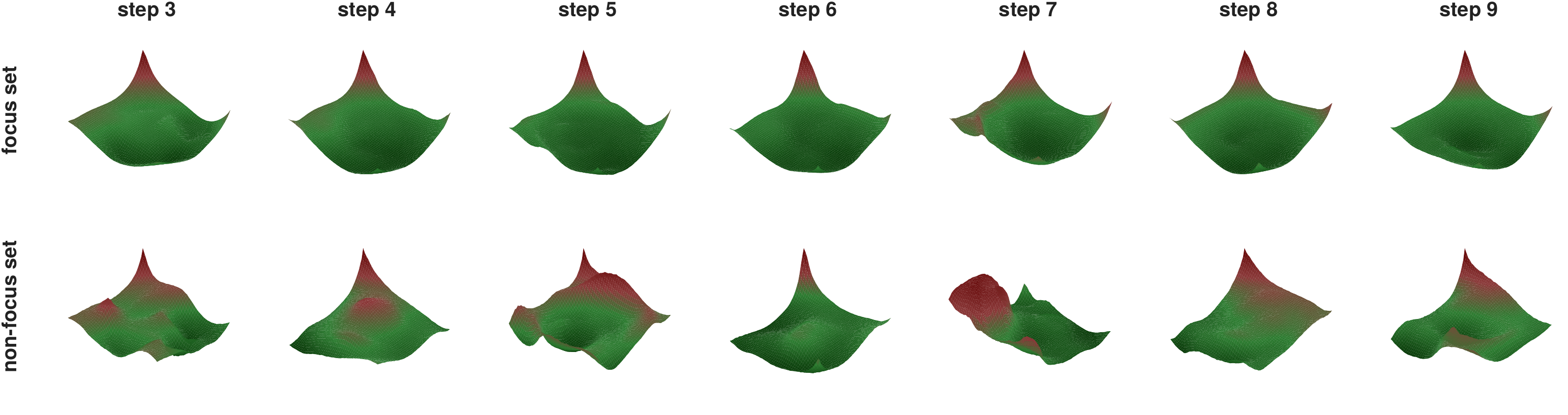}
        \caption{Loss landscape of a representative Sudoku-Extreme puzzle across thinking steps. Details in \Cref{adx:diag-landscape}.}
        \label{fig:loss-landscape}
        \vspace{-1em}
    \end{figure}

    Following \citet{li2018visualizinglosslandscapeneural}, we visualize the loss landscape.
    \Cref{fig:loss-landscape} shows that the focus-set loss landscape remains visually similar across thinking steps, while the non-focus landscape changes substantially (curvature flip rate $0.39$ vs.\ $0.03$ for the focus loss; details in \Cref{adx:diag-landscape}), indicating that adaptive supervision provides a smoother and more consistent loss landscape across steps and filters out rugged loss components.

      \subsubsection{Gradients Align with the Unrolled Terminal Gradient}
      \label{exp:gradient-align}

    Canonically, the TRM training should minimize the negative log-likelihood of the ground-truth solution after multiple training steps $N_{\mathrm{sup}}$, which implies the loss $\ell^{(N_{\mathrm{sup}})}$.
    An unrolled training would thus lead to the contribution of the gradient from step $k$ in the form of $J^{(k)\top}\,\Phi^{(N_{\mathrm{sup}},k)\top}\,\nabla\ell^{(N_{\mathrm{sup}})}$, where
    $J^{(k)}=\frac{\partial h^{(k)}}{\partial \theta}$ the Jacobian of the state after step $k$  with respect to the parameters $\theta$, and $\Phi^{(N_{\mathrm{sup}},k)}=\frac{\partial h^{(N_{\mathrm{sup}})}}{\partial h^{(k)}}$ is the Jacobian of the final state with respect to state after step $k$.
    Conditioned on correct positions $\mathrm{C}^{(N_{\mathrm{sup}})}$ at step $N_{\mathrm{sup}}$, we thus call this step $k$ gradient contribution the \emph{unrolled terminal gradient}:
    \begin{equation}
    g^{(k)}_{\mathrm{term}}=J^{(k)\top}\,\Phi^{(N_{\mathrm{sup}},k)\top}\,\nabla\ell^{(N_{\mathrm{sup}})}_{\mathrm{C}^{(N_{\mathrm{sup}})}},
        \label{eq:terminal-credit-main}
    \end{equation}
    Though direct unrolled training leads to poor performance due to optimization instability~(\Cref{adx:unroll}), we view this unrolled terminal gradient direction $g^{(k)}_{\mathrm{term}}$ an important reference direction since it reflects the inference-aligned direction that improves correctness likelihood.
    
    On the other hand, TRM detaches the state between thinking steps, so step $k$ is trained only through its own log-likelihood-based loss $\ell^{(k)}$.
    We hypothesize that restricting $\ell^{(k)}$ to the focus set gives a local gradient that is a better proxy for this missing signal: a focus position is likely to keep its value in later steps, so its gradient at step $k$ resembles its final gradient, whereas a non-focus position is still likely to change.

\begin{figure}[!t]
    \centering
    \includegraphics[width=0.90\linewidth]{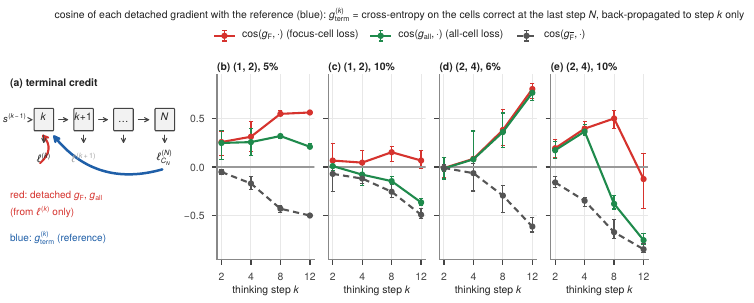}
    \centering
    \vspace{-1em}
    \caption{(a) Illustration of the detached gradients and the terminal gradient $g^{(k)}_{\mathrm{term}}$. (b) to (e) Cosine similarity of $g^{(k)}_{\mathrm{F}}$, $g^{(k)}_{\mathrm{all}}$, and $g^{(k)}_{\overline{\mathrm{F}}}$ with $g^{(k)}_{\mathrm{term}}$ at each thinking step $k$. Panel titles give $(H, L)$ and the training progress. Error bars show min and max over three batches of 768 puzzles each.
    Finding: detached focus-set gradient aligns with terminal gradient, while non-focus set gradient diverges.}
    \vspace{-1em}
    \label{fig:credit-correct}
    \end{figure}

    Let $\ell^{(k)}_{\mathrm{F}}=\sum_{u\in\mathrm{F}^{(k)}}\ell^{(k)}_u$ and $\ell^{(k)}_{\overline{\mathrm{F}}}=\sum_{u\in\overline{\mathrm{F}}^{(k)}}\ell^{(k)}_u$ be the unnormalized losses on the focus and non-focus positions,
    The detached gradients are
\begin{equation}
    g^{(k)}_{\mathrm{all}}=J^{(k)\top}\nabla\ell^{(k)},\qquad
    g^{(k)}_{\mathrm{F}}=J^{(k)\top}\nabla\ell^{(k)}_{\mathrm{F}},\qquad
    g^{(k)}_{\overline{\mathrm{F}}}=g^{(k)}_{\mathrm{all}}-g^{(k)}_{\mathrm{F}}.
\end{equation}
    To verify the hypothesis, we compute the cosine similarity between $g^{(k)}_{\mathrm{term}}$ and each of $g^{(k)}_{\mathrm{F}}$, $g^{(k)}_{\mathrm{all}}$, and $g^{(k)}_{\overline{\mathrm{F}}}$ on the same TRM checkpoint. In nearly all settings (\Cref{fig:credit-correct}), $g^{(k)}_{\mathrm{F}}$ is more aligned with $g^{(k)}_{\mathrm{term}}$ than $g^{(k)}_{\mathrm{all}}$, whereas $g^{(k)}_{\overline{\mathrm{F}}}$ is anti-aligned with it; this holds only early in training (\Cref{fig:credit-across}), since the norm of $g^{(k)}_{\mathrm{term}}$ soon grows by several orders of magnitude above the detached gradient and all cosines approach zero. The focus and non-focus gradients also conflict directly, with a negative inner product for all pairs of thinking steps (\Cref{fig:grad} in \Cref{adx:diag-grad}).

\vspace{-0.5em}
\section{Discussion}
\vspace{-0.5em}
Our results suggest that adaptive supervision can operate within a single example along recursive
depth. As the model’s state changes, so does the set of output components that can provide useful
supervision. This connects AS-TRM to active or online selection of supervision: a training policy can decide
which parts of an example should exert a gradient at each thinking step. 

The same principle may apply more broadly across LRRMs, as well as to looped transformers~\citep{saunshi2025reasoning,geiping2026scaling,jeddi2026loopformer} and
recursive language models~\citep{zhang2025recursive}, when intermediate predictions are supervised through a limited gradient
horizon. The central challenge is obtaining a reliable
signal of partial progress. Task structure provides such a signal for Sudoku and Maze, but many
domains lack a readily verifiable frontier. In these domains, confidence or self-generated intermediate answers may be frontier proxy.
We think the success of \sysname delivers promising active supervision avenues for these broader domains and architectures, and we leave further investigation in these scenarios as future work.

\section{Conclusion}

We identified a state-supervision mismatch along recursive depth in LRRMs trained with deep supervision and step-local gradients, such as TRMs, where each thinking step is supervised with the full answer although it can derive only part of it, and proposed \sysname, which adaptively selects the supervised targets from the model's current predictions, so that supervision expands with the model's reasoning progress along both recursive depth and training. Instantiated on TRM, this simple change drastically improves training effectiveness or training efficiency on all three tasks. We hope this work provides insight into training LRRMs more efficiently and effectively.

\section*{Acknowledgments}
We thank Mengyao Zhai for valuable feedback and helpful discussions.
This work was supported in part by the Natural Sciences and Engineering Research Council of Canada (NSERC) and by Mitacs in partnership with RBC Borealis.
This research was enabled in part by computational resources provided by RBC Borealis and the Digital Research Alliance of Canada.

\bibliography{bib}
\bibliographystyle{preprint_style}

\appendix
\crefalias{section}{appendix}
\crefalias{subsection}{appendix}
\crefalias{subsubsection}{appendix}
\appendix

\clearpage
\newcommand{\adxentry}[3]{\noindent\hspace{#1}\hyperref[#2]{\ref*{#2}\enspace #3}\dotfill\pageref*{#2}\par}
\begingroup
\noindent{\large\bfseries Appendix Contents}\par\vspace{0.6em}
\small
\adxentry{0em}{adx:related}{\textbf{Extended Related Work}}
\adxentry{1.5em}{adx:related-recursive}{Connection to Latent Recursive Reasoning Models}
\adxentry{1.5em}{adx:related-loop}{Connection to Looped Models}
\adxentry{1.5em}{adx:related-curriculum}{Connection to Curriculum Learning}
\adxentry{1.5em}{adx:related-active}{Connection to Active Learning}
\adxentry{1.5em}{adx:related-close}{Connection to Closely Related Work}
\adxentry{0em}{adx:lrrm}{\textbf{Latent Recursive Reasoning Models (LRRM)}}
\adxentry{1.5em}{adx:loop}{Architecture Comparison between HRM and TRM}
\adxentry{1.5em}{adx:unroll}{Unrolled Experiment: Removing the Stop-Gradient}
\adxentry{0em}{adx:exp}{\textbf{Experimental Details}}
\adxentry{1.5em}{adx:tasks}{Task Examples}
\adxentry{3em}{adx:tasks-sudoku}{Sudoku-Extreme}
\adxentry{3em}{adx:tasks-maze}{Maze-Hard}
\adxentry{3em}{adx:tasks-arc}{ARC-AGI-1}
\adxentry{1.5em}{adx:focus}{\sysname: Focus-Set Construction}
\adxentry{3em}{adx:focus-sudoku}{Sudoku-Extreme}
\adxentry{3em}{adx:focus-maze}{Maze-Hard}
\adxentry{3em}{adx:focus-arc}{ARC-AGI-1}
\adxentry{1.5em}{adx:exp-baselines}{Baselines}
\adxentry{3em}{adx:exp-spl}{Self-Paced Learning (SPL)}
\adxentry{3em}{adx:exp-dis}{Deep Improvement Supervision (DIS)}
\adxentry{1.5em}{adx:exp-hparams}{Hyperparameters and Compute}
{\adxentry{3em}{adx:wallclock}{Wall-Clock Cost}}
\adxentry{1.5em}{adx:ablation}{Additional Ablations}
\adxentry{3em}{adx:ablation-frontier}{Sudoku-Extreme Frontier Ablation}
\adxentry{3em}{adx:ablation-sensitivity}{Sensitivity Analysis on Sudoku-Extreme}
\adxentry{3em}{adx:ablation-maze}{Maze-Hard Data Augmentation}
\adxentry{3em}{adx:ablation-max}{Results under \atmax Evaluation}
\adxentry{1.5em}{adx:diag}{Details for Experimental Analysis}
\adxentry{3em}{adx:diag-grad}{Gradient Interference}
\adxentry{3em}{adx:diag-landscape}{Loss Landscape}
\adxentry{3em}{adx:diag-dynamics}{Attention Dynamics on a Single Puzzle}
\adxentry{3em}{adx:diag-residual}{Convergence of the Recursion}
\adxentry{3em}{adx:diag-difficulty}{Halting Adapts to Puzzle Difficulty}
\adxentry{3em}{adx:gradient-view}{Alignment with the Terminal Credit}
{\adxentry{1.5em}{adx:generality}{Generality}}
{\adxentry{3em}{adx:learned-selector}{A Learned Selector}}
{\adxentry{3em}{adx:general-setting}{Towards More General Settings}}
\adxentry{0em}{adx:failed-experiments}{\textbf{Failed Experiments}}
\endgroup
\clearpage

\begin{table}[!ht]
\centering
\small
\caption{Notation used throughout the paper.}
\label{tab:notation}
\begin{tabular}{@{}ll@{}}
\toprule
\textbf{Symbol} & \textbf{Meaning} \\
\midrule
\multicolumn{2}{@{}l}{\textit{Model and recursion}} \\
$x$ & problem input \\
$n$, $u \in \{1, \dots, n\}$ & number of output positions (e.g.\ the cells of a grid) and a position index \\
$y, z \in \mathbb{R}^{n \times d}$ & answer state and latent scratchpad, $d$-dimensional embedding per position \\
$h^{(k)}$ & state $(y^{(k)}, z^{(k)})$ after step $k$ \\
$(H, L)$ & numbers of high-level and low-level inner cycles \\
$\theta$ & parameters shared across all thinking steps \\
$G_\theta^{H,L}$ & one thinking step, $h^{(k)} = G_\theta^{H,L}(x, \mathrm{sg}(h^{(k-1)}))$ \\
$\mathrm{sg}(\cdot)$ & stop-gradient (detach) \\
$k \in \{1, \dots, N_{\mathrm{sup}}\}$ & thinking step (supervision step); $N_{\mathrm{sup}}$ is the maximum number of steps \\
$\hat{y}^{(k)}$, $q^{(k)}$ & answer prediction $f_O(y^{(k)})$ and halting logit $f_Q(y^{(k)})$ after step $k$ \\
$f_O$, $f_Q$ & answer decoder and halting head \\
$t$ & training iteration (optimizer step) \\
$n_{\mathrm{layers}}$ & number of layers of the recurrent network \\
$D$ & effective depth per thinking step, $H(L+1)\,n_{\mathrm{layers}}$ \\
\midrule
\multicolumn{2}{@{}l}{\textit{Supervision}} \\
$y^\star$ & ground-truth solution \\
$\ell_u^{(k)}$, $\ell^{(k)}$ & cross-entropy at position $u$ after step $k$, and its sum over positions \\
$\mathrm{CE}$, $\mathrm{BCE}$, $\mathbf{1}[\cdot]$ & cross-entropy, binary cross-entropy, indicator \\
$\mathcal{L}^{(k)}$ & loss of step $k$ in TRM: answer loss plus halting BCE \\
$\mathcal{L}_{\text{\sysname}}^{(k)}$ & adaptive supervision loss of step $k$ (\Cref{eq:adaptive-loss}) \\
$\mathrm{F}_t^{(k)}$, $\overline{\mathrm{F}}_t^{(k)}$ & focus and non-focus set of positions (indices $t$, $k$ dropped when clear) \\
$\mathrm{T}_t^{(k)}$, $\mathrm{R}_t^{(k)}$ & trusted set and derivable frontier, $\mathrm{F} = \mathrm{T} \cup \mathrm{R}$ \\
$\ell_{\mathrm{F}}^{(k)}$, $\ell_{\overline{\mathrm{F}}}^{(k)}$ & unnormalized loss summed over the focus and the non-focus positions \\
$\lambda$ & relative weight of non-focus positions \\
$\tau$ & confidence threshold above which a correctly predicted cell is trusted \\
$d^\star$ & length of a shortest path from start to goal in a maze \\
$\mathcal{U}$, $\delta_k$ & non-clue cells of a puzzle; relative residual of the answer state at step $k$ (\Cref{adx:diag-residual}) \\
$S_m(a)$ & first training step at which method $m$ reaches accuracy $a$ (speedup) \\
\midrule
\multicolumn{2}{@{}l}{\textit{Terminal credit (\Cref{adx:gradient-view})}} \\
$J^{(k)}$, $\Phi^{(j,k)}$ & $\partial h^{(k)} / \partial \theta$ with $h^{(k-1)}$ fixed; $\partial h^{(j)} / \partial h^{(k)}$ \\
$\mathrm{C}^{(k)}$ & cells correct after step $k$, $\{u : \hat{y}^{(k)}_u = y^\star_u\}$ \\
$\mathcal{R}$ & terminal reward $|\mathrm{C}^{(N_{\mathrm{sup}})}|$ \\
$g^{(k)}_{\mathrm{F}}$, $g^{(k)}_{\mathrm{all}}$, $g^{(k)}_{\overline{\mathrm{F}}}$ & detached gradients of step $k$ under the focus, dense, and non-focus loss; $g^{(k)}_{\mathrm{all}} = g^{(k)}_{\mathrm{F}} + g^{(k)}_{\overline{\mathrm{F}}}$ \\
$g^{(k)}_{\mathrm{term}}$ & credit of step $k$ from the terminal reward (cross-entropy on $\mathrm{C}^{(N_{\mathrm{sup}})}$) \\
$P$ & Adam preconditioner (\Cref{adx:diag-grad}) \\
\bottomrule
\end{tabular}
\end{table}

\begin{table}[!ht]
\centering
\scriptsize
\caption{Evaluation metrics.}
\label{tab:metrics}
\begin{tabular}{@{}lll@{}}
\toprule
\textbf{Task} & \textbf{Metric} & \textbf{Meaning} \\
\midrule
Sudoku-Extreme & exact match\athalt & solved exactly at the step where the halting head fires \\
Sudoku-Extreme & exact match\atmax & solved exactly after all $N_{\mathrm{sup}}$ steps, ignoring the halting head \\
Sudoku-Extreme & exact match\haltormax & solved exactly at the first step where the halting head fires, or at step $N_{\mathrm{sup}}$ if it never fires \\
Sudoku-Extreme & coverage\athalt & the halting head fires within $N_{\mathrm{sup}}$ steps \\
Maze-Hard & valid shortest path & the predicted path is a valid shortest path from start to goal \\
ARC-AGI-1 & \passtwo & the task is solved by one of two attempts \\
\bottomrule
\end{tabular}
\end{table}

\clearpage

\section{Extended Related Work}
\label{adx:related}

\subsection{Connection to Latent Recursive Reasoning Models}
\label{adx:related-recursive}

A recent line of work investigates whether small recurrent architectures, which we refer to as LRRMs (\Cref{sec:intro}), can substitute for large language models on algorithmic reasoning tasks such as ARC-AGI, Sudoku, and maze path-finding~\citep{chollet2019measureintelligence, wang2025hierarchicalreasoningmodel}. \citet{wang2025hierarchicalreasoningmodel} proposed the Hierarchical Reasoning Model (HRM), an early LRRM that couples two recurrent modules operating at distinct timescales and trains them with a one-step gradient approximation, deep supervision, and adaptive computation time. \citet{jolicoeurmartineau2025morerecursivereasoningtiny} argued that neither the hierarchy nor its fixed-point justification is essential, showing that a single two-layer network recursively refining a latent state alongside a candidate answer matches or exceeds HRM at a fraction of the parameter budget. Subsequent extensions either enlarge capacity within the same paradigm~\citep{gao2025universalreasoningmodel} or strengthen the architectural prior, as in the symbol-equivariant formulation of \citet{freinschlag2026symbolequivariantrecurrentreasoningmodels}, which matches prior models with far fewer augmentations and extrapolates zero-shot to Sudoku grid sizes on which both HRM and TRM fail outright. Equilibrium Reasoners (EqR;~\citealp{huang2026equilibriumreasonerslearningattractors}) intervene on the input side of the recursion: randomized state initialization broadens which attractor basins are reachable during training, and noise injection perturbs the state fed into each iteration to avoid premature convergence to incorrect fixed points, encouraging convergence toward solution-aligned attractors and improving test-time scaling. Deep Improvement Supervision (DIS;~\citealp{asadulaev2026latentreasoningtrmssecretly}) interprets recursive refinement as policy improvement and introduces scheduled intermediate targets, one per fixed corruption level, to guide each step; because the schedule ties each target to a specific step, DIS forgoes adaptive halting and always runs the full schedule.
We compare \sysname with the two most related of these works, EqR and DIS, in \Cref{adx:related-close}.

\subsection{Connection to Looped Models}
\label{adx:related-loop}

Scaling computational depth, either through explicit chain-of-thought reasoning \citep{wei2023chainofthoughtpromptingelicitsreasoning, li2024chainthoughtempowerstransformers} or through increased architectural depth \citep{merrill2025littledepthgoeslong}, has been shown to expand the computational capabilities of Transformers, particularly on inherently serial, multi-step reasoning problems.
    Looped models pursue the second route without adding parameters, by repeatedly applying a shared block.
    Universal Transformers \citep{dehghani2019universaltransformers} first shared weights across depth and paired this with adaptive computation time~\citep{graves2017adaptivecomputationtimerecurrent}.
    Huginn \citep{geiping2026scaling} and Ouro \citep{zhu2026scalinglatentreasoninglooped} bring looping to language-model scale, the former to scale test-time computation and the latter to learn how many iterations to spend on each input, while HRM and TRM \citep{wang2025hierarchicalreasoningmodel, jolicoeurmartineau2025morerecursivereasoningtiny} apply it with small networks on algorithmic puzzles.
    Training such models can be characterized along two dimensions: (i) the gradient horizon, which determines how far the gradient of each loss propagates through the iterative computation, and (ii) the loss construction, which determines which parts of the computation contribute to the objective.
    Along the first, gradients propagate through the fully unrolled computation in Universal Transformers, through a truncated window of the final iterations in Huginn, and only within each thinking step, with the recurrent state detached across thinking-step boundaries, in HRM and TRM.
    Along the second, Universal Transformers and Huginn supervise only the final state, whereas Ouro, HRM, and TRM combine losses at multiple depths, with every output unit weighted independently of the model's per-unit progress.
    Our method operates on the second dimension under a step-wise horizon, adapting which units enter the objective at each depth according to the model's current predictions.

\subsection{Connection to Curriculum Learning}
\label{adx:related-curriculum}

Curriculum learning orders or reweights supervision according to what the learner can currently absorb. \citet{10.1145/1553374.1553380} introduced the idea in its modern form, framing it as a continuation method that improves both convergence speed and the quality of the minima reached under non-convex objectives. Since an external difficulty measure is rarely available, self-paced learning (SPL)~\citep{2997189.2997322} 
instead derives the ordering from the learner's own current state. Most subsequent work operates at the granularity of whole training examples, deciding which samples to keep or defer: prioritizing points that are learnable, worth learning, and not yet learnt~\citep{mindermann2022prioritizedtrainingpointslearnable}, or using per-example confidence and its variability across epochs to separate easy, ambiguous, and hard regions of a dataset~\citep{swayamdipta2020datasetcartographymappingdiagnosing}. A smaller body of work moves below the example level: \citet{lin2025rho1tokensneed} exclude individual easy tokens that contribute little gradient signal, and \citet{amani2026rlreasoningadaptivelyrevealing} vary how much of the target sequence is revealed for each sample according to past reward. In all of these cases, however, the target itself remains fixed. Closest to our setting, \citet{goldberg-nivre-2013-training} observe that training against a single canonical derivation is unnecessarily restrictive when many derivations are valid, and derive a dynamic oracle that supplies correct targets from whatever state the model actually reaches, though without any notion of progression over training. We combine the two: the target is determined dynamically from the model's current predictions, and the supervised region expands over training as the model becomes able to absorb it.

\subsection{Connection to Active Learning}
\label{adx:related-active}

Active learning decides, at each round, which examples have their labels revealed to the model~\citep{active-learning-literature-survey}. Our method can be viewed as an online, unit-level form of active learning.
        All labels are available, but at each thinking step only the labels of units in the focus set enter the loss, and the remaining labels do not participate in that step's update.
        The two settings differ in the scarce resource.
        Active learning is constrained by annotation cost, whereas reasoning models are constrained by their stage-wise capacity relative to the complexity of the complete solution of the current task: when the recurrent state is detached across steps, a target that requires more computation than one step provides cannot be used effectively.
        The selection criteria also differ.
        Classical uncertainty sampling favors the points on which the model is least certain~\citep{lewis1994sequentialalgorithmtrainingtext}, whereas we exclude currently unreachable units even when they are the most uncertain.
        This choice is consistent with two findings from the active learning literature.
        Uncertainty-based selection can repeatedly pick outliers that the model is unable to learn, which cancels its benefit~\citep{karamcheti2021mindoutliersinvestigatingnegative}.
        When the model's competence is low relative to the task, selecting typical, easy points outperforms selecting uncertain ones \citep{hacohen2022activelearningbudgetopposite}.
        Our focus set is a dynamic version of this principle: reachability is determined by the model's current predictions, and the set of revealed labels expands to harder units as the model improves.

\subsection{Connection to Closely Related Work}
\label{adx:related-close}

EqR and DIS are the two closest works, and each shares one part of our goal with \sysname. We compare them along what they change, what they aim for, and where we differ.

\paragraph{Equilibrium Reasoners (EqR).}
EqR~\citep{huang2026equilibriumreasonerslearningattractors} views a recursive model as a learned dynamical system and asks when extra test-time iterations help. Its answer is that the model must learn task-conditioned attractors: stable fixed points of the latent state that coincide with valid solutions. To shape these attractors, EqR perturbs the \emph{input side} of the recursion during training, with randomized initial states (so that solution-aligned basins are reachable from many starting points) and noise injected into every iteration (so that trajectories do not settle in spurious fixed points early). At test time, it scales along depth and breadth, and uses the fixed-point residual to select among restarts.

\sysname does not touch the input side. The initial state and the recursion are those of TRM, no noise is injected, and the only change is which output positions each thinking step is supervised on. Our method is therefore different from EqR in mechanism, but we observe behavior consistent with EqR: the recursion keeps decreasing and  converges to a small number and additional test-time iterations continue to improve accuracy. Following EqR, we measure the relative residual of the answer state when the recursion runs far beyond the training budget (\Cref{adx:diag-residual}). Under \sysname the residual keeps falling and exact match keeps improving (\Cref{fig:evidence}(c, d)), whereas TRM keeps a high residual and its exact match decays. The recursion under \sysname thus settles for most puzzles and additional iterations become useful, which is the behavior EqR sets out to induce. We also keep adaptive halting, as EqR does, and \Cref{adx:diag-difficulty} shows that the halting step tracks puzzle difficulty.

The two methods act on different parts of training. EqR changes the input side of the recursion; \sysname changes only which positions are supervised.

\paragraph{Deep Improvement Supervision (DIS).}
DIS~\citep{asadulaev2026latentreasoningtrmssecretly} interprets each recursion step of TRM as a policy-improvement step, and trains it against a sequence of intermediate targets $y^{\dagger}_1, \dots, y^{\dagger}_{N_{\mathrm{sup}}} = y^{\star}$ produced by a corruption schedule with decreasing noise. It uses a small fixed number of steps ($N_{\mathrm{sup}} = 6$), conditions the model on the step index, and drops the halting head. It was proposed and evaluated mainly on ARC-AGI and N-Queens; on Sudoku, its authors report only an MLP backbone, where it matches TRM but learns more slowly and suggests that the generic corruption targets may not fit that task.

\sysname shares DIS's diagnosis: the final target is a poor signal at every depth, and step-specific supervision gives better credit assignment. The two differ in how the step-specific target is chosen:
\begin{itemize}[leftmargin=*, topsep=2pt, itemsep=1pt]
\item \emph{Open loop versus closed loop.} DIS fixes the target of step $k$ in advance as a function of $k$ alone, so every puzzle follows the same schedule. \sysname chooses the supervised positions from the model's current prediction (\Cref{tab:focus-rules}), so the supervision follows how far each puzzle has actually progressed. A hard puzzle stays at a small focus set for more steps.
\item \emph{Where the label is used.} DIS trains the model toward corrupted solutions at early steps, so the target at a position that is not yet revealed is a wrong or input value. \sysname always uses the true label, and decides only \emph{whether} to supervise a position. Positions outside the focus set are down-weighted rather than pushed toward a wrong value. The random-$M$ ablation (\Cref{tab:frontier_ablation}), which supervises an arbitrary subset of positions of the same size, recovers only part of the gain ($72.7$ versus $77.6$).
\item \emph{Halting.} A schedule that ends at step $N_{\mathrm{sup}}$ leaves no target before the last step, so DIS cannot use a halting head (\Cref{adx:exp-dis}). The focus set has no such end point, so \sysname keeps TRM's halting unchanged, and the number of steps adapts to difficulty.
\end{itemize}
Empirically, \sysname outperforms our DIS reproduction on Sudoku-Extreme and Maze-Hard at every recursion depth we tried, and is on par with the reported DIS number on ARC-AGI-1 (\Cref{table: main result}). This is consistent with the DIS authors' remark that a generic corruption schedule need not match the structure of Sudoku, and with the schedule-free choice of positions being what helps there. DIS casts recursive supervision as policy improvement, through an advantage margin between the pre- and post-reasoning policy, whereas our analysis (\Cref{adx:gradient-view}) asks how well the detached gradient on the cells the model can currently get right agrees with the credit of the terminal outcome. We regard them as different ways of attacking the same credit-assignment problem, not as competing explanations.

\clearpage
\section{Latent Recursive Reasoning Models (LRRM)}
\label{adx:lrrm}

\subsection{Architecture Comparison between HRM and TRM}
\label{adx:loop}

\Cref{tab:loop} compares the loop structure of HRM and TRM.
HRM uses two modules with separate parameters: the low-level module $f_L$ updates $z_L$ $L$ times for every update of $z_H$ by the high-level module $f_H$, the answer is decoded from $z_H$, and the halting head is trained with Q-learning.
TRM replaces both modules with a single two-layer network $g_\theta$: it updates the latent state $z$ from $(x, y, z)$ $L$ times and then the answer $y$ from $(y, z)$ once, the answer is decoded from $y$, and the halting head is trained with binary cross-entropy.
In both models one thinking step, written $G^{H,L}_\theta$ in \Cref{sec:trm}, repeats this cycle $H$ times, and the recurrent states are detached between thinking steps (\Cref{eq:stop-grad}). Within a step, the first $H - 1$ cycles run without gradients; TRM backpropagates through the full last cycle, whereas HRM uses a one-step gradient through only the last low-level and high-level updates.
Counting the layers applied in one thinking step gives the effective depth $D = H(L + 1)\, n_{\text{layers}}$ reported in \Cref{table: main result}, with $n_{\text{layers}} = 4$ for HRM and $2$ for TRM.

\begin{table}[!ht]
\centering
\caption{Loop structure of HRM and TRM.}
\label{tab:loop}
\small
\begin{tabular}{llccc}
\toprule
Loop & & Count & HRM & TRM \\
\midrule
Inner & low level & $L$ & $z_L \leftarrow f_L(z_L, z_H, x)$ & $z \leftarrow g_\theta(x, y, z)$ \\
      & high level & $H$ & $z_H \leftarrow f_H(z_H, z_L)$ & $y \leftarrow g_\theta(y, z)$ \\
Outer & deep supervision & $N_{\mathrm{sup}}$ & $z_L, z_H$ detached and reused & $y, z$ detached and reused \\
\midrule
\multicolumn{3}{l}{Parameters} & $\theta_L$ and $\theta_H$ & $\theta$ \\
\multicolumn{3}{l}{Answer decoded} & by $f_O$ from $z_H$ & from $y$ \\
\multicolumn{3}{l}{Halting term} & $f_Q(z_H)$, Q-learning & $f_Q(y)$, BCE \\
\multicolumn{3}{l}{Forward, one thinking step} & $\big(f_H \circ f_L^{\circ L}\big)^{\circ H}$ & $\big(g_\theta \circ g_\theta^{\circ L}\big)^{\circ H}$ \\
\multicolumn{3}{l}{Backward path} & $f_H \circ f_L$ & $g_\theta \circ g_\theta^{\circ L}$ \\
\multicolumn{3}{l}{Layers per module application} & 4 & 2 \\
\multicolumn{3}{l}{Forward depth per thinking step} & $4H(L+1)$ & $2H(L+1)$ \\
\bottomrule
\end{tabular}
\end{table}

\subsection{Unrolled Experiment: Removing the Stop-Gradient}
\label{adx:unroll}

TRM detaches the latent state between thinking steps, so with detach, step $k$ receives only the immediate credit of its own loss (\Cref{prop:credit}).
We test removing this stop-gradient.
All $N_{\mathrm{sup}}$ thinking steps run in one forward pass with the state carried across steps without detaching, so a loss at step $j$ reaches every earlier step $k \leq j$ through $\Phi^{(j,k)}$.
Let $\ell^{(k)}$ be the cross-entropy of the answer at step $k$ and $K_i$ the halting step of sample $i$.
We backpropagate two choices of losses, which differ in the credit that step $k$ receives (notation of \Cref{adx:gradient-view}).
\begin{itemize}
    \item \emph{Terminal credit.} Only the answer at the halting step is supervised, so step $k \leq K_i$ receives the credit of the terminal loss (cf.\ \Cref{eq:terminal-credit}),
    \begin{equation}
    g^{(k)} = J^{(k)\top} \Phi^{(K_i,k)\top} \nabla \ell^{(K_i)}\big(h^{(K_i)}\big).
    \end{equation}
    \item \emph{Credit-to-go.} Every step up to $K_i$ is supervised, so step $k$ receives its immediate credit plus the delayed (future) credit of all later steps (\Cref{eq:present-future}),
    \begin{equation}
    g^{(k)} = J^{(k)\top} \sum_{j=k}^{K_i} \Phi^{(j,k)\top} \nabla \ell^{(j)}\big(h^{(j)}\big).
    \end{equation}
\end{itemize}
The halting head is trained with $\mathrm{BCE}\big(q^{(k)}_i, \mathbf{1}[\hat{y}^{(k)}_i = y^\star_i]\big)$ at every step up to $K_i$.
With credit-to-go, this loss is backpropagated through the trajectory like the cross-entropy.
With terminal credit, the halting head reads a detached state, so it adds no credit to earlier steps.
Other settings follow the Sudoku-Extreme recipe.

\Cref{tab:unroll} shows that unrolling hurts with either credit.
At $N_{\mathrm{sup}} = 16$, exact match\haltormax with credit-to-go plateaus at 44.8\%, about 15 points below TRM.
With terminal credit it peaks at 42.9\% at 26k steps and then declines slowly, about 17 points below TRM.
It learns faster early on, but stalls after the first quarter of training.
At $N_{\mathrm{sup}} = 8$, credit-to-go collapses to memorization after 20k steps.

\begin{table}[!ht]
\centering
\caption{Removing the stop-gradient between thinking steps on Sudoku-Extreme, $(H, L) = (1, 2)$. The terminal-credit variant is a single run, and we report its peak over evaluations.}
\label{tab:unroll}
\begin{tabular}{lcc}
\toprule
Training & $N_{\mathrm{sup}}$ & Exact match\haltormax (\%) \\
\midrule
TRM, with detach & 16 & 59.9 \\
Unrolled, credit-to-go & 16 & 44.8 \\
Unrolled, terminal credit & 16 & 42.9 \\
Unrolled, credit-to-go & 8 & 30.7 \\
\bottomrule
\end{tabular}
\end{table}

\clearpage
\section{Experimental Details}
\label{adx:exp}

\subsection{Task Examples}
\label{adx:tasks}

\subsubsection{Sudoku-Extreme}
\label{adx:tasks-sudoku}

\begin{figure}[!ht]
\centering
\includegraphics[width=\linewidth]{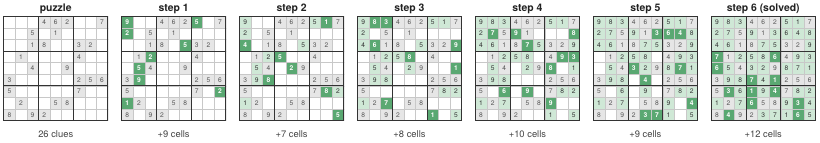}
\caption{Solving a Sudoku-Extreme test puzzle step by step. Gray cells are clues, dark green cells are filled at the current step, and light green cells were filled at earlier steps.}
\label{fig:task-sudoku}
\end{figure}

Each puzzle is a $9 \times 9$ grid with some given digits (clues), and every empty cell must be filled so that each row, column, and $3 \times 3$ box contains each digit exactly once.
\Cref{fig:task-sudoku} solves one test puzzle step by step: at each step, every cell whose value follows directly from the digits already on the board is filled, and the cells filled in one step make new cells follow in the next.
This is the kind of progress that the frontier of \sysname tracks along thinking steps.
Most Sudoku-Extreme puzzles are harder than this example: such direct filling alone solves only 2{,}271 of the first 20{,}000 test puzzles.

\subsubsection{Maze-Hard}
\label{adx:tasks-maze}

\begin{figure}[!ht]
\centering
\includegraphics[width=\linewidth]{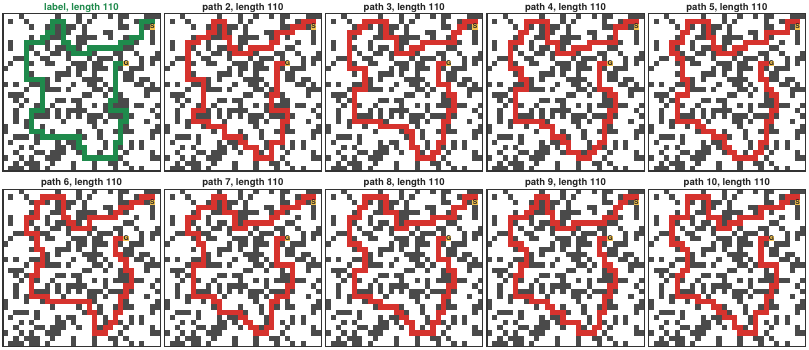}
\caption{Ten different shortest paths from S to G in one Maze-Hard test maze, all of length 110. Dark cells are walls. The dataset labels only the first (green); the other nine are equally valid solutions.}
\label{fig:task-maze}
\end{figure}

Each input is a $30 \times 30$ grid with walls, a start cell S, and a goal cell G, and the target is a shortest path from S to G.
A maze usually has many shortest paths: wherever a path can pass an obstacle on either side, or make the same moves in a different order, with the same number of steps, both choices are shortest, and these choices multiply along the path.
Every one of the 1{,}000 test mazes has more than one shortest path, and the median maze has about 3.8 million.
The dataset, however, labels only one of them; the shortest path that differs most from the label differs in a median of 34 cells.
\Cref{fig:task-maze} shows ten of the roughly $3 \times 10^{11}$ shortest paths of one test maze; all have length 110, and only the first is labeled.
For this reason we evaluate valid shortest paths rather than exact match against the label (\Cref{sec:experiment}), and \sysname supervises the shortest path most consistent with the current prediction (\Cref{adx:focus-maze}).

\subsubsection{ARC-AGI-1}
\label{adx:tasks-arc}

\begin{figure}[!ht]
\centering
\includegraphics[width=0.75\linewidth]{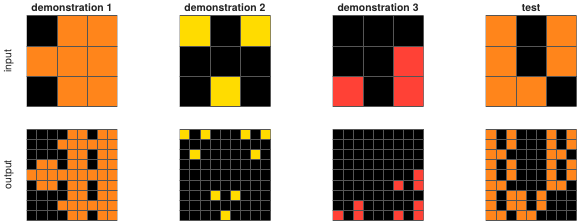}
\caption{An ARC-AGI-1 training task (007bbfb7): three demonstration pairs and the test pair.}
\label{fig:task-arc}
\end{figure}

Each task gives a few demonstration input--output pairs, and the model must infer the underlying transformation and apply it to a test input.
In the task of \Cref{fig:task-arc}, the $3 \times 3$ input is expanded into a $9 \times 9$ output by placing a copy of the input wherever the input has a colored cell.
Every output cell depends on the whole input through the transformation, so progress is naturally judged per puzzle rather than per cell, which is why \sysname selects at the puzzle level on ARC-AGI-1 (\Cref{adx:focus-arc}).
We use 300 augmentations per task.

\begin{figure}[!ht]
\centering
\includegraphics[width=0.75\linewidth]{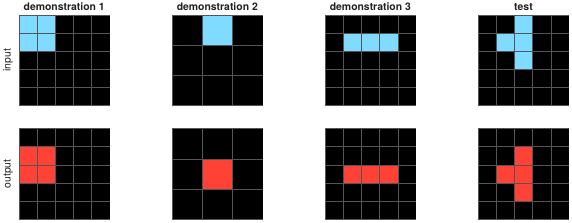}
\caption{An ARC-AGI-1 training task (a79310a0): three demonstration pairs and the test pair.}
\label{fig:task-arc2}
\end{figure}

A different kind of task is shown in \Cref{fig:task-arc2}: the input contains a single object, and the output is the same object moved down by one cell and recolored from light blue to red.
Here the rule combines a spatial shift with a color change, whereas the task in \Cref{fig:task-arc} builds the output by tiling.

\clearpage
\subsection{\texorpdfstring{\sysname}{AS-TRM}: Focus-Set Construction}
\label{adx:focus}

\Cref{tab:focus-rules} gives the selection rules and hyperparameters for each task; the subsubsections below describe each construction in detail.

    \begin{table}[!ht]
        \caption{Task-specific selection rules and hyperparameters.
        $\tau$ is the confidence threshold; the frontier budget controls
        $|\mathrm{R}_t^{(k)}|$; $N_{\mathrm{unsolved}}$ denotes the number of
        unsolved puzzles in the batch.}
        \label{tab:focus-rules}
        \centering
        \scriptsize
        \setlength{\tabcolsep}{3pt}
        \renewcommand{\arraystretch}{1.12}
        \begin{tabular}{
            >{\raggedright\arraybackslash}p{0.09\linewidth}
            >{\raggedright\arraybackslash}p{0.19\linewidth}
            >{\raggedright\arraybackslash}p{0.25\linewidth}
            >{\raggedright\arraybackslash}p{0.22\linewidth}
            >{\raggedright\arraybackslash}p{0.09\linewidth}
            >{\raggedright\arraybackslash}p{0.04\linewidth}}
            \toprule
            \textbf{Task}
            & \textbf{Trusted-set rule}
            & \textbf{Frontier construction}
            & \textbf{Frontier budget}
            & $\boldsymbol{\tau}$
            & $\boldsymbol{\lambda}$ \\
            \midrule
    
            Sudoku-Extreme
            & Correctly predicted cells with confidence $\geq\tau$.
            & Apply naked-single and hidden-single constraint propagation
              from the trusted cells; select newly derivable cells.
            & $|\mathrm{R}_t^{(k)}|\leq 20$
            & $0.95$
            & $0$ \\
            \addlinespace
    
            Maze-Hard
            & Cells on a shortest path that are predicted as path
              with confidence $\geq\tau$.
            & Extend the trusted chains from the start and from the
              goal by $w$ distance layers along the shortest-path cells.
            & $w = \mathrm{round}(0.2d^\star)$ layers per end
            & $0.9$
            & $0$ \\
            \addlinespace
    
            ARC-AGI-1
            & Puzzles with every output cell predicted correctly.
            & Rank unsolved puzzles by mean per-cell cross-entropy;
              select the lowest-loss puzzles.
            & $|\mathrm{R}_t^{(k)}|\approx 0.3N_{\mathrm{unsolved}}$
            & ---
            & $0.11$ \\
            \bottomrule
        \end{tabular}
    \end{table}

\subsubsection{Sudoku-Extreme}
\label{adx:focus-sudoku}

The trusted set $\mathrm{T}^{(k)}_t$ contains the cells that are predicted correctly with confidence at least $\tau$.
Starting from the clues and the trusted cells, we apply naked-single and hidden-single propagation.
The frontier $\mathrm{R}^{(k)}_t$ contains the newly derived cells, capped at $|\mathrm{R}^{(k)}_t| \leq 20$ per puzzle.

\subsubsection{Maze-Hard}
\label{adx:focus-maze}

Maze-Hard \citep{wang2025hierarchicalreasoningmodel} records one shortest path per maze, although a maze can admit exponentially many valid shortest paths from start to goal.
Let $d_S(u)$ and $d_G(u)$ be the shortest-path distances of a cell $u$ from the start and the goal, $d^\star$ the length of a shortest path, and $\mathrm{SP} = \{u : d_S(u) + d_G(u) = d^\star\}$ the cells that lie on at least one shortest path.
We therefore select, at every step, the shortest path $\pi^\star$ with maximum overlap with the high-confidence predictions. It is found by dynamic programming over the cells of $\mathrm{SP}$, ordered by $d_S$, and maximizes the number of cells that are predicted as path with confidence at least $\tau$; ties are broken by a fixed neighbor order.
Because $\pi^\star$ is chosen from the model's predictions rather than fixed by the dataset label, the target stays consistent with the input under flip and rotation augmentation.

The trusted set $\mathrm{T}^{(k)}_t$ contains the cells of $\mathrm{SP}$ that are predicted as path with confidence at least $\tau$.
The frontier is defined by distance layers from both ends of the path.
Let $e_S$ ($e_G$) be the largest $d_S$ ($d_G$) that is reached from the start (goal) through a 4-connected chain of trusted cells, and let $w = \mathrm{round}(0.2\,d^\star)$.
The focus set contains the cells of $\mathrm{SP}$ in the window $\{u \in \mathrm{SP} : d_S(u) \leq e_S + w \ \text{or}\ d_G(u) \leq e_G + w\}$.
It contains the two trusted chains, and the frontier $\mathrm{R}^{(k)}_t$ is the rest of the window, i.e., it extends the chains by $w$ layers, at most $0.2\,d^\star$ layers per end.
A trusted cell that is not connected to an end and lies outside the window is not supervised.

The supervised set is larger than the focus set.
Cells that lie on no shortest path carry no ambiguity about which shortest path is chosen, so all wall cells and all open cells outside $\mathrm{SP}$ are always supervised as fixed targets.
The only cells that are deferred are the cells of $\mathrm{SP}$ outside the window.
The target of a supervised cell is the path token if it lies on $\pi^\star$ and its input token otherwise, with start and goal kept; in particular, cells of $\mathrm{SP}$ inside the window that are not on $\pi^\star$ are supervised as open cells.
The per-sample loss is the mean over the supervised cells, i.e., \Cref{eq:adaptive-loss} with $\lambda = 0$ for this supervised set.

\subsubsection{ARC-AGI-1}
\label{adx:focus-arc}

ARC-AGI-1 predictions are governed by a global transformation, so we select at the puzzle level.
The trusted set $\mathrm{T}^{(k)}_t$ contains the puzzles whose output is predicted entirely correctly at step $k$.
The frontier $\mathrm{R}^{(k)}_t$ contains roughly $0.3 N_{\mathrm{unsolved}}$ of the unsolved puzzles with the lowest mean per-cell cross-entropy.
Non-focus puzzles are weighted by $\lambda = 0.11$.

\subsection{Baselines}
\label{adx:exp-baselines}

We compare against TRM, self-paced learning (SPL) \citep{2997189.2997322}, and Deep Improvement Supervision (DIS) \citep{asadulaev2026latentreasoningtrmssecretly}.
\sysname selects what to supervise within a sample, along recursive depth.
SPL selects whole samples, along training time.
DIS keeps the full sample but replaces the target at each thinking step by a scheduled intermediate target.

\subsubsection{Self-Paced Learning (SPL)}
\label{adx:exp-spl}
At optimizer step $t$ of a $t_{\max}$-step run, SPL ranks the samples in the batch by their error rate, i.e., the fraction of wrong cells, and keeps the easiest fraction $p(t)$.
The selection is recomputed at every supervision step $k$ from the error rate of the step-$k$ prediction, so a sample that is dropped at one thinking step can be kept at another; a dropped sample receives no answer-loss gradient at that step.
The kept fraction grows linearly:
\begin{equation}
p(t) = p_{\mathrm{start}} + (1 - p_{\mathrm{start}}) \min\left(1, \frac{t}{\rho\, t_{\max}}\right).
\label{eq:spl}
\end{equation}
We use $p_{\mathrm{start}} = 0.3$ and $\rho = 0.5$ on Sudoku-Extreme and Maze-Hard without further tuning on these datasets, and $p_{\mathrm{start}} = 0.6$ and $\rho \approx 0.93$ on ARC-AGI-1.
On ARC-AGI-1, we also tried $p_{\mathrm{start}} = 0.3$, but it barely learns when training from scratch, so we use $0.6$.
On Sudoku-Extreme, $p_{\mathrm{start}} = 0.3$ is close to the fraction of given cells in a puzzle ($\approx 0.31$), i.e., the cells that \sysname trusts at the start of training.

\subsubsection{Deep Improvement Supervision (DIS)}
\label{adx:exp-dis}

DIS supervises thinking step $k$ against an intermediate target $y^{\dagger}_k$ instead of the full solution $y^{\star}$, where $y^{\dagger}_{N_{\mathrm{sup}}} = y^{\star}$ and the targets move monotonically from the puzzle input toward the solution.
We reimplement it on Sudoku-Extreme and Maze-Hard with the same TRM backbone, data, optimizer, and training budget as TRM, and change only the supervision.
The intermediate targets follow a linear path from the input to the solution: for a puzzle with $m$ positions that differ between input and solution, $y^{\dagger}_k$ reveals the solution values at a random subset of $\lfloor k\,m / N_{\mathrm{sup}} \rfloor$ of these positions and keeps the input values elsewhere.
The step index is provided to the model through a learned embedding.
DIS has no halting head, so each sample always runs the full $N_{\mathrm{sup}}$ thinking steps and \haltormax coincides with \atmax. This is inherent to its design: the intermediate targets are corrupted solutions on a schedule that ends at the last step, so halting has no target before the last step. We follow the setting of the DIS paper for the schedule.
On ARC-AGI-1 we quote the number reported by the DIS authors.
\Cref{tab:dis-hparams} lists the full configuration of our DIS runs.
Everything not listed there is shared with TRM (\Cref{tab:hparams-sudoku,tab:hparams-maze,tab:hparams-arc}): hidden size 512, 8 attention heads, 2 layers, MLP expansion 4, RoPE, stablemax cross-entropy, Adam-Atan2 with $(\beta_1, \beta_2) = (0.9, 0.95)$, learning rate $10^{-4}$ with 2k warmup steps, EMA rate 0.999, weight decay 1.0, and puzzle embeddings of length 16 and dimension 512 with the same learning rate and weight decay.
Each configuration is trained with 3 seeds, and we evaluate every 5000 epochs on Sudoku-Extreme and every 100 epochs on Maze-Hard.

\begin{table}[!ht]
\centering
\caption{Configuration of the DIS runs. Rows in the lower block differ from TRM.}
\label{tab:dis-hparams}
\small
\begin{tabular}{lcc}
\toprule
 & Sudoku-Extreme & Maze-Hard \\
\midrule
Recursion depth $(H, L)$          & $(1,2)$, $(2,4)$, $(3,6)$ & $(1,2)$ \\
$N_{\mathrm{sup}}$                & \multicolumn{2}{c}{6 (as in the DIS paper)} \\
Global batch size                 & 768   & 128 \\
Training epochs                   & 50k   & 10k \\
LR schedule                       & constant & cosine to $0.5\times$ \\
\midrule
Intermediate target               & \multicolumn{2}{c}{linear path from input to solution} \\
\bottomrule
\end{tabular}
\end{table}

\clearpage
\subsection{Hyperparameters and Compute}
\label{adx:exp-hparams}

\Cref{tab:hparams-sudoku,tab:hparams-maze,tab:hparams-arc} list the training hyperparameters for Sudoku-Extreme, Maze-Hard, and ARC-AGI-1, respectively.
All tasks use the TRM architecture with hidden size 512, 8 attention heads, 2 layers, MLP expansion 4, and a maximum of $N_{\mathrm{sup}} = 16$ thinking steps with halting exploration probability $0.1$.
The recursion depth $(H, L)$ of each run is given in \Cref{table: main result}.
TRM, \sysname, and SPL use the same hyperparameters, including $N_{\mathrm{sup}} = 16$; \sysname only changes which output positions are supervised (\Cref{tab:focus-rules}). DIS uses the same backbone, data, and optimizer, but $N_{\mathrm{sup}} = 6$ and the other method-specific settings given in \Cref{adx:exp-baselines} (\Cref{tab:dis-hparams}).
ARC-AGI-1 is configured for 60k epochs ($\approx$311k steps), but we compare all methods at step 116{,}563: training TRM for the full configured 311k steps raises its \passtwo by only about 1 point.

\begin{table}[!ht]
\centering
\caption{Training hyperparameters and compute on Sudoku-Extreme.}
\label{tab:hparams-sudoku}
\scriptsize
\begin{tabular}{lc}
\toprule
Hyperparameter & Value \\
\midrule
Global batch size & 768 \\
Training epochs & 50k \\
Training steps & 65{,}104 \\
Optimizer & Adam-Atan2~\citep{adam-attan2}, $(\beta_1, \beta_2) = (0.9, 0.95)$ \\
Learning rate & $10^{-4}$, 2k warmup steps \\
LR schedule & constant \\
Weight decay & 1.0 \\
Puzzle-embedding LR & $10^{-4}$ \\
Puzzle-embedding weight decay & 1.0 \\
EMA rate & 0.999 \\
Seeds & 5 (3 for DIS) \\
GPUs & RTX PRO 6000 / RTX 6000 Ada / L40S / A100 \\
\bottomrule
\end{tabular}
\end{table}

\begin{table}[!ht]
\centering
\caption{Training hyperparameters and compute on Maze-Hard.}
\label{tab:hparams-maze}
\scriptsize
\begin{tabular}{lc}
\toprule
Hyperparameter & Value \\
\midrule
Global batch size & 128 \\
Training epochs & 10k \\
Training steps & 78{,}125 \\
Optimizer & Adam-Atan2~\citep{adam-attan2}, $(\beta_1, \beta_2) = (0.9, 0.95)$ \\
Learning rate & $10^{-4}$, 2k warmup steps \\
LR schedule & cosine to $0.5\times$ \\
Weight decay & 1.0 \\
Puzzle-embedding LR & $10^{-4}$ \\
Puzzle-embedding weight decay & 1.0 \\
EMA rate & 0.999 \\
Seeds & 5 (3 for DIS) \\
GPUs & RTX PRO 6000 / RTX 6000 Ada / L40S / A100 \\
\bottomrule
\end{tabular}
\end{table}

\begin{table}[!ht]
\centering
\caption{Training hyperparameters and compute on ARC-AGI-1. It is configured for 60k epochs ($\approx$311k steps); we compare all methods at step 116{,}563.}
\label{tab:hparams-arc}
\scriptsize
\begin{tabular}{lc}
\toprule
Hyperparameter & Value \\
\midrule
Global batch size & 768 \\
Training epochs & ${\approx}22.5$k \\
Training steps & 116{,}563 \\
Optimizer & Adam-Atan2~\citep{adam-attan2}, $(\beta_1, \beta_2) = (0.9, 0.95)$ \\
Learning rate & $10^{-4}$, 2k warmup steps \\
LR schedule & constant \\
Weight decay & 0.1 \\
Puzzle-embedding LR & $10^{-2}$ \\
Puzzle-embedding weight decay & 0.1 \\
EMA rate & 0.999 \\
Seeds & 3 \\
GPUs & 4$\times$H100 \\
\bottomrule
\end{tabular}
\end{table}

\begingroup
\subsubsection{Wall-Clock Cost}
\label{adx:wallclock}

\begin{table}[H]
    
    \caption{Time per training step in seconds; ranges span early to late training. Sudoku-Extreme uses $(H, L) = (3, 6)$; Maze-Hard uses a compiled implementation of the focus-set construction with identical outputs.}
    \label{tab:wallclock-step}
    \centering
    \footnotesize
    \begin{tabular}{llcccc}
        \toprule
        Task & GPUs & Focus-set construction (s) & TRM (s) & \sysname (s) & Overhead \\
        \midrule
        Sudoku-Extreme & 1$\times$ RTX PRO 6000 & 0.04--0.10 & 0.60 & 0.64--0.70 & 7--17\% \\
        Maze-Hard & 1$\times$ RTX PRO 6000 & 0.02--0.03 & 0.13 & 0.14--0.16 & 15--26\% \\
        ARC-AGI-1 & 4$\times$ H100 & $< 0.001$ & 0.68 & 0.68 & $\approx 0\%$ \\
        \bottomrule
    \end{tabular}
\end{table}

\begin{table}[H]
    
    \caption{Wall-clock time in hours to reach the same accuracy, computed as the training steps from \Cref{fig:speedup} $\times$ the time per step (\Cref{tab:wallclock-step}).}
    \label{tab:wallclock-acc}
    \centering
    \footnotesize
    \setlength{\tabcolsep}{4pt}
    \begin{tabular}{llccccc}
        \toprule
         & & & Steps & Step & Hours & Wall-clock \\
        Task & GPUs & Accuracy & (TRM / \sysname) & speedup & (TRM / \sysname) & speedup \\
        \midrule
        \multirow{2}{*}{Sudoku-Extreme} & \multirow{2}{*}{1$\times$ RTX PRO 6000} & 0.60 & 29.1k / 20.0k & $1.45\times$ & 4.9 / 3.9 & $1.25\times$ \\
         & & 0.70 & 54.7k / 30.6k & $1.79\times$ & 9.1 / 6.0 & $1.53\times$ \\
        \midrule
        \multirow{3}{*}{Maze-Hard} & \multirow{3}{*}{1$\times$ RTX PRO 6000} & 0.40 & 9.0k / 5.9k & $1.53\times$ & 0.31 / 0.24 & $1.32\times$ \\
         & & 0.65 & 22.9k / 19.9k & $1.15\times$ & 0.8 / 0.8--0.9 & 0.91--$1.00\times$ \\
         & & 0.80 & 32.5k / 29.0k & $1.12\times$ & 1.1--1.2 / 1.2--1.3 & 0.89--$0.97\times$ \\
        \midrule
        \multirow{3}{*}{ARC-AGI-1} & \multirow{3}{*}{4$\times$ H100} & 0.20 & 37.8k / 25.0k & $1.51\times$ & 7.1 / 4.7 & $1.51\times$ \\
         & & 0.30 & 56.4k / 38.9k & $1.45\times$ & 10.6 / 7.3 & $1.45\times$ \\
         & & 0.38 & 82.8k / 69.6k & $1.19\times$ & 15.6 / 13.1 & $1.19\times$ \\
        \bottomrule
    \end{tabular}
\end{table}
\endgroup

\clearpage

\subsection{Additional Ablations}
\label{adx:ablation}

\subsubsection{Sudoku-Extreme Frontier Ablation}
\label{adx:ablation-frontier}

\paragraph{Does the frontier matter, or only its size?} \Cref{tab:frontier_ablation} keeps $\mathrm{T}_t^{(k)}$ and the training recipe fixed and changes only which other cells are supervised.
\emph{Random $M$ cells} supervises as many cells as \sysname at every step, drawn at random from the non-trusted cells; \emph{inverse frontier} supervises exactly the cells \sysname discards.
Matching the number of cells recovers only part of the gain, and inverting the frontier removes it entirely: the frontier is the mechanism, not a budget heuristic.

\begin{table}[!ht]
\centering
\caption{Frontier ablation on Sudoku-Extreme at $(H, L) = (2, 4)$.
All variants share the trusted set $\mathrm{T}_t^{(k)}$ and $N_{\mathrm{sup}} = 16$,
and differ only in the frontier $\mathrm{R}_t^{(k)}$.}
\label{tab:frontier_ablation}
\small
\begin{tabular}{lc}
\toprule
Frontier $\mathrm{R}_t^{(k)}$ & Exact match\haltormax (\%) \\
\midrule
TRM (no frontier)                      & 69.7 \\
Random $M$ cells                       & 72.7 \\
Inverse frontier, $\lambda = 0.1$      & 66.3 \\
Inverse frontier, $\lambda = 0$        & 0.0 \\
\sysname                               & \textbf{77.6} \\
\bottomrule
\end{tabular}
\end{table}

\subsubsection{Sensitivity Analysis on Sudoku-Extreme}
\label{adx:ablation-sensitivity}

\begin{figure}[!ht]
\centering
\begin{subfigure}[t]{0.32\linewidth}
\centering
\includegraphics[width=\linewidth]{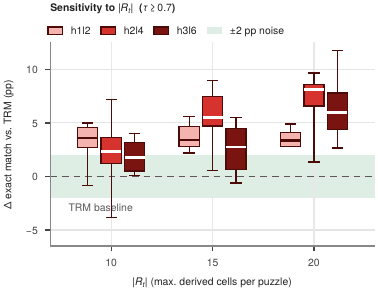}
\caption{Frontier budget $|\mathrm{R}_t|$ ($\tau \geq 0.7$).}
\label{fig:sens_rt}
\end{subfigure}
\hfill
\begin{subfigure}[t]{0.32\linewidth}
\centering
\includegraphics[width=\linewidth]{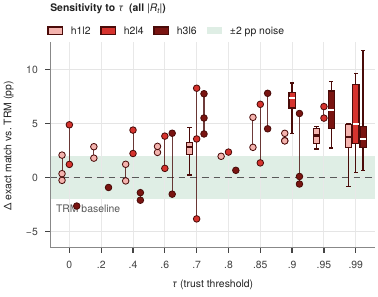}
\caption{Trust threshold $\tau$ (all $|\mathrm{R}_t|$).}
\label{fig:sens_tau}
\end{subfigure}
\hfill
\begin{subfigure}[t]{0.32\linewidth}
\centering
\includegraphics[width=\linewidth]{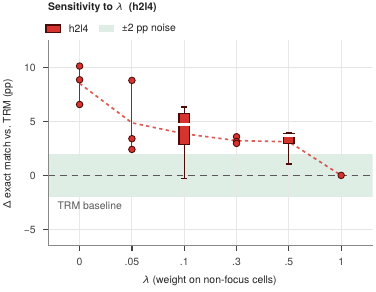}
\caption{Non-focus weight $\lambda$ ($|\mathrm{R}_t| = 20$, $\tau = 0.95$).}
\label{fig:sens_lam}
\end{subfigure}
\caption{Sensitivity of \sysname on Sudoku-Extreme. Each panel is shown at three recursion depths $(H, L)$ (h1l2, h2l4, h3l6 in the legend); $\lambda = 1$ is the TRM baseline by definition. Boxes aggregate all runs at each value (median, quartiles, range; fewer than 4 runs shown as points). The vertical axis is the change in exact match over the same-depth TRM baseline; the green band is the $\pm 2$ pp seed noise of the TRM baseline.}
\label{fig:sensitivity}
\end{figure}

\sysname has three hyperparameters on Sudoku-Extreme: the trust threshold $\tau$, above which a predicted cell seeds the solver, the frontier budget $|\mathrm{R}_t|$, the maximum number of cells derived per puzzle, and the weight $\lambda$ on non-focus cells.
\Cref{fig:sensitivity} sweeps $|\mathrm{R}_t|$, $\tau$, and $\lambda$ at three recursion depths, $(H, L) \in \{(1,2), (2,4), (3,6)\}$.

Performance is best at $|\mathrm{R}_t| \in [15, 20]$ (\Cref{fig:sens_rt}), where \sysname consistently outperforms TRM.
Accuracy plateaus for $\tau \geq 0.85$ (\Cref{fig:sens_tau}), so \sysname is robust to its exact value.
The gain shrinks as $\lambda$ grows (\Cref{fig:sens_lam}) and vanishes at $\lambda = 1$, which recovers the TRM baseline.
We use $\tau = 0.95$ and $|\mathrm{R}_t| = 20$ in \Cref{table: main result}.

\subsubsection{Maze-Hard Data Augmentation}
\label{adx:ablation-maze}

The Maze-Hard gains should not be interpreted as an effect of adaptive masking in isolation.
Maze admits multiple valid shortest paths, while the dataset provides only one canonical target.
Under flip and rotation augmentation, this ambiguity can make the fixed target inconsistent with the transformed input.
\sysname resolves this by constructing supervision from a model-consistent valid shortest path (\Cref{adx:focus-maze}).
On Maze-Hard, \sysname therefore has two components: \emph{adaptive target construction}, which selects among the valid shortest paths a target consistent with the model's current confident predictions, and \emph{adaptive masking}, which defers supervision beyond the current frontier.
\Cref{tab:maze-aug} separates the effects of augmentation, adaptive target construction, and adaptive masking.

\begin{table}[!ht]
\centering
\caption{Maze-Hard ablation. Peak over training, $30 \times 30$ hard mazes, $(H, L) = (1, 2)$; mean over five seeds, standard deviations in parentheses. A check mark means the component is added to TRM; rows without adaptive masking supervise every cell at every thinking step. Augmentation alone collapses. While adaptive target construction contributes more than adaptive masking, adaptive masking still improves unaugmented Maze-Hard.}
\label{tab:maze-aug}
\small

\begin{tabular}{lcccc}
\toprule
Method & Augmentation & Adaptive target & Adaptive masking & \begin{tabular}[c]{@{}c@{}}Valid shortest\\ path\haltormax (\%)\end{tabular} \\
\midrule
TRM & & & & 86.8 {\scriptsize(2.7)} \\
 & $\checkmark$ & & & 7.1 {\scriptsize(7.6)} \\
 & & $\checkmark$ & & 83.7 {\scriptsize(3.1)} \\
 & $\checkmark$ & $\checkmark$ & & 93.9 {\scriptsize(1.9)} \\
\midrule
 & & $\checkmark$ & $\checkmark$ & 84.7 {\scriptsize(3.6)} \\
\sysname & $\checkmark$ & $\checkmark$ & $\checkmark$ & 93.2 {\scriptsize(1.9)} \\
\bottomrule
\end{tabular}
\end{table}

\subsubsection{Results under \atmax Evaluation}
\label{adx:ablation-max}

\begin{figure}[!ht]
\centering
\includegraphics[width=\linewidth]{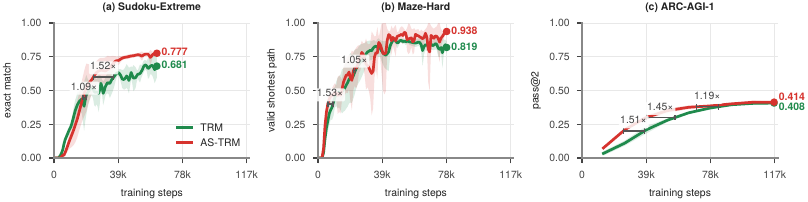}
\caption{Training curves under \atmax, the counterpart of \Cref{fig:speedup}: mean and standard deviation over seeds, with Sudoku-Extreme at $(H, L) = (3, 6)$. Labels at the end of each curve are final values. Brackets mark the training steps at which each method first reaches a threshold, shown only where \sysname is faster.}
\label{fig:speedup-max}
\end{figure}

\Cref{table: main result} reports \haltormax. \Cref{tab:main-max} repeats it under \atmax, which always runs all $N_{\mathrm{sup}}$ thinking steps and ignores the halting head, the protocol used by prior work.
As in the main table, each entry is the peak over training, averaged over seeds, and it comes from the same experiments as \Cref{table: main result}; the footnotes list the exceptions.
DIS has no halting head, so its \atmax equals its \haltormax entry.
For ARC-AGI-1, we report \passtwo at step $116{,}563$, as in the main table.
\Cref{fig:speedup-max} shows the corresponding training curves.

\begin{table}[!ht]
\centering
\caption{Main results under \atmax evaluation. Best result per column in bold, second best underlined. Small numbers in parentheses are standard deviations across seeds. $\Delta$ is the difference between \sysname and the best other method in each column.}
\label{tab:main-max}
\small
\setlength{\tabcolsep}{5pt}
\begin{tabular}{lccccc}
\toprule
& \multicolumn{3}{c}{Sudoku-Extreme (exact match)} & Maze-Hard (valid shortest path) & ARC-AGI-1 (\passtwo) \\
\cmidrule(lr){2-4}\cmidrule(lr){5-5}\cmidrule(l){6-6}
$(H, L)$ & $(1, 2)$ & $(2, 4)$ & $(3, 6)$ & $(1, 2)$ & $(3, 4)$ \\
\midrule
TRM & \underline{62.9}\,{\scriptsize(3.2)} & \underline{67.8}\,{\scriptsize(4.4)} & \underline{72.2}\,{\scriptsize(2.1)} & 89.0\,{\scriptsize(2.5)} & 40.8\,{\scriptsize(1.0)} \\
TRM + SPL & 57.6\,{\scriptsize(6.3)} & 63.1\,{\scriptsize(5.3)} & 69.7\,{\scriptsize(4.5)} & \underline{89.1}\,{\scriptsize(1.0)} & 38.1{\scriptsize{(0.2)}} \\
DIS & 38.0\,{\scriptsize(1.1)} & 64.8\,{\scriptsize(2.5)} & 69.2\,{\scriptsize(1.6)} & 72.0\,{\scriptsize(2.2)} & \underline{41.3}\textsuperscript{$\star$} \\
\midrule
\sysname & \textbf{66.1}\,{\scriptsize(7.2)} & \textbf{73.5}\,{\scriptsize(11.8)} & \textbf{78.5}\,{\scriptsize(2.1)} & \textbf{95.6}\,{\scriptsize(0.5)} & \textbf{41.4}\,{\scriptsize(0.5)} \\
$\Delta$ & \textcolor{darkgreen}{+3.2} & \textcolor{darkgreen}{+5.7} & \textcolor{darkgreen}{+6.3} & \textcolor{darkgreen}{+6.5} & \textcolor{darkgreen}{+0.1} \\
\bottomrule
\end{tabular}
\par\smallskip
\begin{minipage}{0.95\linewidth}
\footnotesize
All other Sudoku-Extreme and Maze-Hard entries use five seeds, except DIS and Maze-Hard SPL, which use three.

\textsuperscript{$\star$} Taken from \citet{asadulaev2026latentreasoningtrmssecretly}.
\end{minipage}
\end{table}

Under \atmax, \sysname is best in all five settings.
Compared with \haltormax, the \atmax entries of TRM and \sysname vary more across seeds on Sudoku-Extreme $(1, 2)$ and $(2, 4)$, since without the halting head a run can overwrite a correct answer in later steps.

\clearpage

\subsection{Details for Experimental Analysis}
\label{adx:diag}

\subsubsection{Gradient Interference}
\label{adx:diag-grad}

Let $g_\mathrm{F}$ and $g_{\overline{\mathrm{F}}}$ denote the gradients of the focus-set and non-focus-set losses.
To quantify how non-focus supervision interferes with learning, we measure the work done by an update $\Delta\theta$ on the focus loss and on the non-focus loss,
\begin{equation}
W_\mathrm{F} = -\langle g_\mathrm{F}, \Delta\theta \rangle, \qquad W_{\overline{\mathrm{F}}} = -\langle g_{\overline{\mathrm{F}}}, \Delta\theta \rangle.
\end{equation}
With the optimizer update
\begin{equation}
\Delta\theta = -\eta P (g_\mathrm{F} + g_{\overline{\mathrm{F}}}),
\end{equation}
where $P \succ 0$ is the Adam preconditioner, the work expands to
\begin{equation}
W_\mathrm{F} = \eta\, g_\mathrm{F}^\top P g_\mathrm{F} + \eta\, g_\mathrm{F}^\top P g_{\overline{\mathrm{F}}}.
\label{eq:work}
\end{equation}
The first term is the solo progress $W_\mathrm{F}^{\mathrm{solo}}$, and the second term is the cross-talk.
We define the slowdown factor
\begin{equation}
\kappa = -\frac{g_\mathrm{F}^\top P g_{\overline{\mathrm{F}}}}{g_\mathrm{F}^\top P g_\mathrm{F}},
\end{equation}
which multiplies the number of training steps by $1/(1 - \kappa)$.
Since $W_\mathrm{F} + W_{\overline{\mathrm{F}}} = \eta (g_\mathrm{F} + g_{\overline{\mathrm{F}}})^\top P (g_\mathrm{F} + g_{\overline{\mathrm{F}}}) \geq 0$, the full loss still decreases, so this interference does not show up on standard training curves.

\begin{figure}[!ht]
\centering
\includegraphics[width=0.5\linewidth]{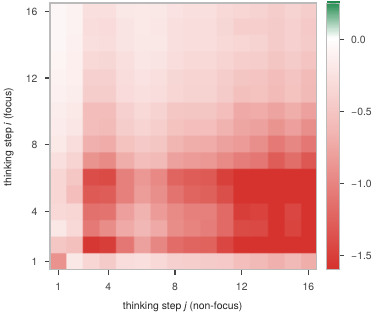}
\caption{Inner product between focus-set gradients at thinking step $i$ and non-focus-set gradients at step $j$, Sudoku-Extreme, $(H, L) = (2, 4)$, 26k steps.}
\label{fig:grad}
\end{figure}

\Cref{fig:grad} plots, for every pair of thinking steps $(i, j)$, the inner product between the focus-set gradient at step $i$ and the non-focus-set gradient at step $j$; with $N_{\mathrm{sup}} = 16$ this gives $16 \times 16 = 256$ entries.
At $(H, L) = (2, 4)$ after 26k steps, all 256 entries are negative (mean $-0.71$), indicating that non-focus gradients consistently push shared parameters against the focus gradients.
Setting $\lambda = 0$ removes this interference.

\subsubsection{Loss Landscape}
\label{adx:diag-landscape}

For puzzle $p$ and thinking step $k$, let $\mathrm{F}_p^{(k)}$ denote the focus set and $\overline{\mathrm{F}}_p^{(k)}$ its complement.
For $S \in \{\mathrm{F}, \overline{\mathrm{F}}\}$, define
\begin{equation}
\bar\ell_S(p, k; \theta) = \frac{1}{|S_p^{(k)}|} \sum_{u \in S_p^{(k)}} \mathrm{CE}\big(f^{k}_\theta(p)_u, y^\star_u\big),
\end{equation}
where $f^{k}_\theta(p)_u$ is the step-$k$ prediction for cell $u$ and $y^\star_u$ is the ground truth.
Following \citet{li2018visualizinglosslandscapeneural}, we visualize
\begin{equation}
\bar\ell^{(p,k)}_S(\alpha, \beta) = \bar\ell_S(p, k; \theta + \alpha d_1 + \beta d_2)
\end{equation}
on a $51 \times 51$ grid over $[-1, 1]^2$, with filter-normalized random directions $d_1, d_2$.

As shown in \Cref{fig:loss-landscape}, the focus-set surfaces keep a consistent geometry across thinking steps, whereas the non-focus-set surfaces change from step to step.
For each puzzle $p$, we fit a quadratic to the grid at each step $k = 2, \dots, N_{\mathrm{sup}}$ ($N_{\mathrm{sup}} = 16$; step 1 excluded) and compute the Hessian
\begin{equation}
\mathrm{Hess}^{(k)}_S = \nabla^2_{(\alpha,\beta)} \bar\ell^{(p,k)}_S(0, 0) \in \mathbb{R}^{2 \times 2},
\end{equation}
with eigenvalues $\mu^{(k)}_{\min} < \mu^{(k)}_{\max}$.
$\mu^{(k)}_{\min} > 0$ indicates a bowl and $\mu^{(k)}_{\min} < 0$ a saddle.
The flip rate is
\begin{equation}
\mathrm{fr}^{(p)} = \frac{1}{N_{\mathrm{sup}} - 2} \sum_{k=2}^{N_{\mathrm{sup}}-1} \mathbf{1}\left[\mu^{(k)}_{\min} \mu^{(k+1)}_{\min} < 0\right],
\end{equation}
the fraction of consecutive steps at which the local geometry switches between bowl and saddle.

We average over the 375 training puzzles (out of a batch of 768) whose non-focus set is non-empty, i.e., at least 3 cells at 4 or more steps.
At the 20.8k TRM checkpoint, $\mathrm{fr}_\mathrm{F} = 0.03$ and $\mathrm{fr}_{\overline{\mathrm{F}}} = 0.39$: the non-focus surface flips roughly $13\times$ more often.
The same pattern holds at 39k (0.05 vs.\ 0.38) and 65k (0.03 vs.\ 0.37).
The focus set thus provides a depth-consistent optimization signal, whereas the non-focus set alternates between helpful and harmful supervision across steps.

\subsubsection{Attention Dynamics on a Single Puzzle}
\label{adx:diag-dynamics}

\begin{figure}[!ht]
\centering
\includegraphics[width=0.62\linewidth]{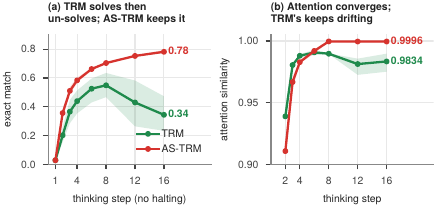}
\caption{Rollout without halting for 16 thinking steps on 512 Sudoku-Extreme test puzzles, $(H, L) = (2, 4)$, mean over three matched pairs of checkpoints (shaded: range across pairs). (a)~Exact match after $k$ steps. (b)~Per-cell attention similarity between consecutive steps, median over 28,572 non-clue cells of the same puzzles.}
\label{fig:attn-panels}
\end{figure}

\begin{figure}[!ht]
\centering
\includegraphics[width=\linewidth]{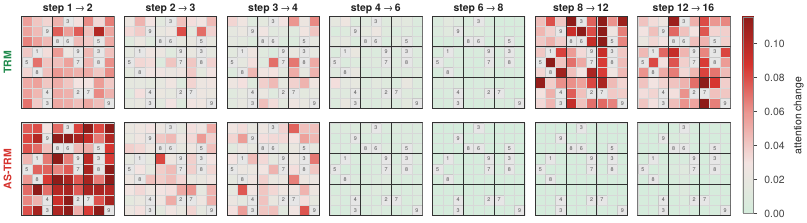}
\caption{Per-cell attention change between consecutive thinking steps on one Sudoku-Extreme test puzzle, $(H, L) = (2, 4)$, halting disabled. Green cells keep their attention, red cells change it; gray cells are clues. TRM's attention changes again after step~8, when it overwrites the solved board (\Cref{fig:attn-panels}, subfigure~(a)); the attention of \sysname stays stable.}
\label{fig:attn-change}
\end{figure}

\Cref{fig:attn-panels} shows, over three matched pairs of checkpoints, that TRM solves puzzles and then unsolves them and that its attention keeps drifting; \Cref{fig:attn-change} explains subfigure~(a) at the level of a single puzzle.
We take one Sudoku-Extreme test puzzle at $(H, L) = (2, 4)$, run both models for 16 thinking steps with halting disabled, and color each cell by how much its attention changes between consecutive steps, $1 - \cos(a^{(k)}_u, a^{(k-1)}_u)$, where $a^{(k)}_u$ is the head-averaged attention distribution of cell $u$ at step $k$.
Both models solve this puzzle at step~3, and the attention of both settles by steps 4--8.
After step~8, TRM's attention starts changing again across most of the board, and TRM overwrites its solution: 11 cells are wrong at step~12 and 41 at step~16.
The attention of \sysname stays unchanged, and its answer remains correct through step~16.
This is the per-puzzle view of subfigure~(b) of \Cref{fig:attn-panels}: under dense supervision the recursion keeps moving after it has reached the answer.

\subsubsection{Convergence of the Recursion}
\label{adx:diag-residual}

\paragraph{Setup of \Cref{fig:evidence}(c, d).}
We use the same pair of $(H, L) = (2, 4)$ checkpoints as \Cref{fig:attn-change} and the same 512 Sudoku-Extreme test puzzles.
Starting from the learned initial states, each model applies its thinking step 1024 times with halting disabled, $64$ times the training budget of $N_{\mathrm{sup}} = 16$.
At every step we record the relative residual $\delta_k = \|y^{(k)}_u - y^{(k-1)}_u\| / \|y^{(k-1)}_u\|$ of the answer state of each non-clue cell $u$, averaged over the non-clue cells of each puzzle, and report the median and interquartile range over puzzles; exact match after step $k$ is computed from the step-$k$ prediction.
In the figures, every step is plotted up to step 16. Later steps are sampled at about 40 log-spaced points between step 16 and step 1024, and each plotted value is the average (for the residual, the median) over the steps within $10\%$ of that step index; for example, the point at step 500 averages steps 455 to 550. This only smooths the curves for readability: the end-point labels in the figures are unsmoothed.
All curves come from a single pair of checkpoints, so they do not show variability across seeds.

\begin{figure}[!ht]
\centering
\includegraphics[width=0.5\linewidth]{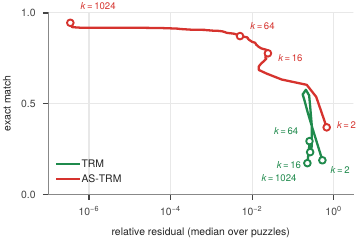}
\caption{Exact match against the median relative residual, one point per thinking step (same rollout as \Cref{fig:evidence}(c, d)). Circles mark steps $2$, $16$, $64$, and $1024$.}
\label{fig:residual-traj}
\end{figure}

\paragraph{Evidence.}
\Cref{fig:evidence}(c, d) show that the residual of TRM stays high while its state keeps moving after the answer is reached, and its exact match decays.
The residual of \sysname keeps decreasing, and its exact match keeps improving past the training budget.
Under \sysname the recursion therefore settles for most puzzles but not for all of them: some puzzles still have a large residual at step 1024, and some are still unsolved. All these results come from a single pair of checkpoints.
\Cref{fig:residual-traj} plots exact match against the median residual: \sysname moves toward low residual and high exact match together, whereas TRM stays at high residual.

\subsubsection{Halting Adapts to Puzzle Difficulty}
\label{adx:diag-difficulty}

Because \sysname keeps TRM's halting head unchanged (\Cref{sec:trm}), we ask whether the number of thinking steps it uses reflects puzzle difficulty.
We label every Sudoku-Extreme test puzzle as easy, medium, or hard with a solving-technique-based difficulty scorer, and split the same 512 test puzzles used in \Cref{fig:evidence,fig:attn-panels,fig:attn-change} into 66 easy, 132 medium, and 314 hard puzzles.
For the three matched checkpoint pairs of \Cref{fig:attn-panels}, taken at the end of training, we run each model with halting enabled and record, per puzzle, the step at which it halts and whether its answer is then correct.
Exact match\athalt in this analysis is the fraction of the puzzles of a tier that halt within the budget and are solved at the halting step. It is therefore not the accuracy among halted puzzles, which is close to $0.989$ in \Cref{fig:evidence}(a).
These checkpoints are different from the 3 TRM and 3 \sysname training runs of \Cref{fig:evidence}(a, b) (Sudoku-Extreme, $(H, L) = (2, 4)$), and the end-of-training TRM checkpoints are below the peak values of \Cref{table: main result}, so the absolute values here are not comparable to those.

\begin{figure}[!ht]
\centering
\includegraphics[width=\linewidth]{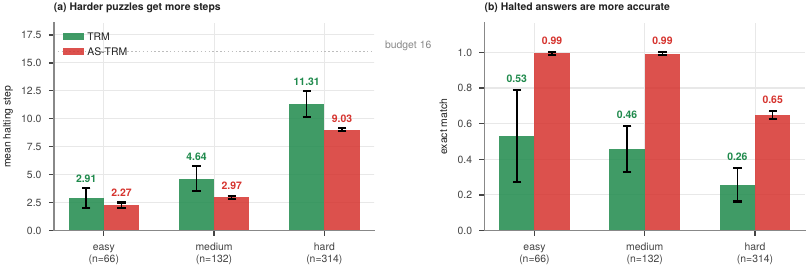}
\caption{Sudoku-Extreme, by difficulty tier, mean $\pm$ sd over the three checkpoint pairs of \Cref{fig:attn-panels}, same 512 test puzzles as \Cref{fig:evidence}.
(a)~Mean halting step (halting enabled).
(b)~Exact match\athalt: fraction of the tier's puzzles that halt and are solved at the halting step.}
\label{fig:difficulty-halt}
\end{figure}

\Cref{fig:difficulty-halt}a shows that \sysname's halting step increases monotonically with difficulty and is consistent across checkpoints: mean $2.3$ steps on easy, $3.0$ on medium, and $9.0$ on hard puzzles.
TRM does not show this pattern as cleanly: mean $2.9$, $4.6$, and $11.3$ steps, with substantially higher variance across checkpoints on every tier (\Cref{fig:difficulty-halt}a, error bars).
\Cref{fig:difficulty-halt}b shows this is not merely thinking less: \sysname's exact match\athalt is $0.99$ on easy, $0.99$ on medium, and $0.65$ on hard puzzles, against TRM's $0.53$, $0.46$, and $0.26$, respectively.
Preserving the halting head therefore lets \sysname allocate computation where it is needed, spending few steps on easy puzzles and more on hard ones, while also answering more accurately at every difficulty level of these checkpoints.

\subsubsection{Alignment with the Terminal Credit}
\label{adx:gradient-view}

\Cref{exp:gradient-align} asks whether the detached gradient of the focus-cell loss is a better proxy for the unrolled terminal gradient than the dense one.
This subsection gives the definitions and the full measurements; it is an analysis of the gradients that detachment leaves, and \sysname itself uses no sampling, policy gradient, or reinforcement learning.
Notation is listed in \Cref{tab:notation}.

\paragraph{Terminal reward and detached credit.}
A recursive model produces a trajectory of states $h^{(1)}, \dots, h^{(N_{\mathrm{sup}})}$, and what ultimately matters is the terminal prediction.
For cell-decomposable tasks such as Sudoku, let $\mathrm{C}^{(k)} = \{u : \hat{y}^{(k)}_u = y^\star_u\}$ be the cells that are correct after step $k$, and let the terminal reward be the number of cells correct at the last thinking step,
\begin{equation}
\mathcal{R} = \big|\mathrm{C}^{(N_{\mathrm{sup}})}\big| .
\label{eq:terminal-reward}
\end{equation}
Let $h^{(k)} = f_\theta(h^{(k-1)})$ with $f_\theta = G^{H,L}_\theta$ (\Cref{eq:stop-grad}), $J^{(k)} = \partial f_\theta(h^{(k-1)}) / \partial \theta$ at fixed $h^{(k-1)}$, and $\Phi^{(j,k)} = \partial h^{(j)} / \partial h^{(k)}$ for $j \geq k$, with $\Phi^{(k,k)} = I$.

\begin{proposition}[immediate and delayed credit]
\label{prop:credit}
\begin{equation}
\nabla_\theta \sum_{j=1}^{N_{\mathrm{sup}}} \ell^{(j)}(h^{(j)}) = \sum_{k=1}^{N_{\mathrm{sup}}} J^{(k)\top} \Big[ \underbrace{\nabla \ell^{(k)}(h^{(k)})}_{\text{immediate}} + \underbrace{\textstyle\sum_{j>k} \Phi^{(j,k)\top} \nabla \ell^{(j)}(h^{(j)})}_{\text{delayed}} \Big],
\label{eq:present-future}
\end{equation}
and the detached gradient (\Cref{eq:stop-grad}) is $\sum_k J^{(k)\top} \nabla \ell^{(k)}(h^{(k)})$.
\end{proposition}

\begin{proof}
$\mathrm{d}h^{(j)} / \mathrm{d}\theta = \sum_{k \leq j} \Phi^{(j,k)} J^{(k)}$; substitute into $\nabla_\theta \ell^{(j)} = (\mathrm{d}h^{(j)}/\mathrm{d}\theta)^\top \nabla \ell^{(j)}(h^{(j)})$ and exchange the sums. Detachment sets $\mathrm{d}h^{(j)} / \mathrm{d}\theta = J^{(j)}$.
\end{proof}

Detachment removes the path $h^{(k)} \to h^{(k+1)} \to \dots \to h^{(N_{\mathrm{sup}})}$, so step $k$ is trained only by its own loss and never observes whether the same update increases $\mathcal{R}$ after further recursion.
Which cells to supervise at step $k$ therefore determines how well this local update agrees with the credit that the terminal outcome would have sent.

\paragraph{Gradient alignment.}
Since $\mathcal{R}$ is not differentiable, we use the cross-entropy on the cells that are correct at the last step, $\ell^{(N_{\mathrm{sup}})}_{\mathrm{C}^{(N_{\mathrm{sup}})}}$ with $\mathrm{C}^{(N_{\mathrm{sup}})}$ held fixed, and backpropagate it to the parameters as used at step $k$ only:
\begin{equation}
g^{(k)}_{\mathrm{term}} = J^{(k)\top} \Phi^{(N_{\mathrm{sup}},k)\top} \nabla \ell^{(N_{\mathrm{sup}})}_{\mathrm{C}^{(N_{\mathrm{sup}})}} ,
\label{eq:terminal-credit}
\end{equation}
the credit that the terminal reward would have sent to step $k$ without detachment.
The detached gradients at step $k$ are
\begin{equation}
g^{(k)}_{\mathrm{F}} = J^{(k)\top} \nabla \ell^{(k)}_{\mathrm{F}^{(k)}},
\qquad
g^{(k)}_{\mathrm{all}} = J^{(k)\top} \nabla \ell^{(k)},
\qquad
g^{(k)}_{\overline{\mathrm{F}}} = J^{(k)\top} \nabla \ell^{(k)}_{\overline{\mathrm{F}}^{(k)}},
\end{equation}
with $g^{(k)}_{\mathrm{all}} = g^{(k)}_{\mathrm{F}} + g^{(k)}_{\overline{\mathrm{F}}}$, all computed on the same TRM checkpoint and differing only in the loss.
The intuition of \Cref{exp:gradient-align} predicts
\begin{equation}
\text{(i)}\ \cos\!\big(g^{(k)}_{\mathrm{F}}, g^{(k)}_{\mathrm{term}}\big) > \cos\!\big(g^{(k)}_{\mathrm{all}}, g^{(k)}_{\mathrm{term}}\big),
\qquad
\text{(ii)}\ \cos\!\big(g^{(k)}_{\overline{\mathrm{F}}}, g^{(k)}_{\mathrm{term}}\big) < 0 .
\label{eq:predictions}
\end{equation}

\begin{figure}[!ht]
\centering
\includegraphics[width=\linewidth]{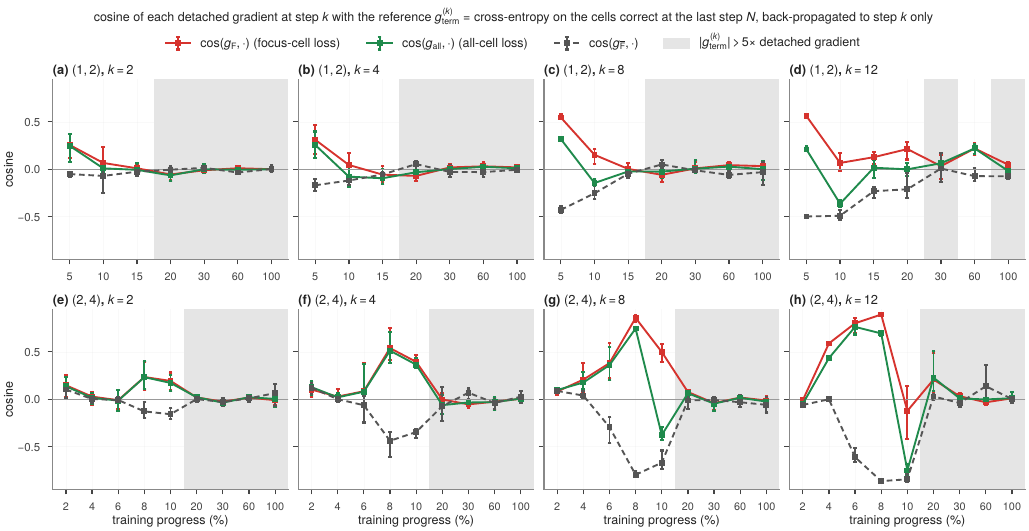}
\caption{The comparison of \Cref{fig:credit-correct} across training, for $(H, L) = (1, 2)$ (seed 1, $5$--$100\%$ of training) and $(2, 4)$ ($2$--$100\%$), at thinking steps $k \in \{2, 4, 8, 12\}$. Grey background: $g^{(k)}_{\mathrm{term}}$ exceeds the detached gradient by more than a factor of $5$, where the comparison is not informative. Error bars show the range over three batches of 768 puzzles.}
\label{fig:credit-across}
\end{figure}

We use $N_{\mathrm{sup}} = 16$, $k \in \{2, 4, 8, 12\}$, and $3 \times 768$ training puzzles, for $(H, L) = (1, 2)$ at $5\%$ and $10\%$ of training with three seeds, and $(H, L) = (2, 4)$ at $2$, $4$, $6$, $8$, and $10\%$ with one seed.
Prediction (i) holds in $22/24$ settings for $(1, 2)$ and in $18/20$ for $(2, 4)$; all exceptions are ties, at $k \leq 4$ for $(1, 2)$ and at $2\%$ of training for $(2, 4)$ (\Cref{fig:credit-correct}).
Prediction (ii) holds for $(1, 2)$ in all but two near-zero settings ($\cos(g^{(k)}_{\overline{\mathrm{F}}}, g^{(k)}_{\mathrm{term}}) \in [-0.55, 0.03]$) and for $(2, 4)$ from $6\%$ of training on ($[-0.86, -0.01]$), increasingly so at larger $k$.
For $(2, 4)$ at $2$--$4\%$ it fails, with values between $-0.06$ and $0.12$: before the model has learned the rules, supervising any cell still helps later steps.
Across training (\Cref{fig:credit-across}), the separation appears from about $6\%$ of training on, peaks around $8$--$10\%$, and vanishes once $g^{(k)}_{\mathrm{term}}$ exceeds the detached gradient by a large factor, where all cosines approach zero.
Restricted to the cells outside the focus set at step $k$ but correct at step $N_{\mathrm{sup}}$, which still require later reasoning and make up about $4\%$ of the cells, $\cos(g^{(k)}_{\overline{\mathrm{F}}}, g^{(k)}_{\mathrm{term}}) \in [-0.41, -0.03]$ and $\cos(g^{(k)}_{\mathrm{F}}, g^{(k)}_{\mathrm{term}}) \in [0.15, 0.50]$ on another $3 \times 768$ puzzles at $5$--$6\%$ of training.
These observations show that, early in training, the focus-cell loss gives a local update direction better aligned with terminal credit, and the non-focus part points against it.

\paragraph{Limits.}
The check is first-order and local.
Without restricting the reference to correct cells, the two detached gradients are about equally aligned, since on cells that stay wrong the cross-entropy also rewards spreading probability, which does not change $\mathcal{R}$; restricting instead to puzzles that are fully correct at the end leaves almost no non-focus cells, so the two losses nearly coincide.
The check is informative only early in training, because later $g^{(k)}_{\mathrm{term}}$ exceeds the detached gradient by one to three orders of magnitude.
The cell-wise reward is exact for decomposable tasks such as Sudoku; on ARC-AGI-1 the natural unit is coarser and derivability is approximated at the puzzle level.
None of these results by itself establishes higher final accuracy or faster training, which are evaluated in the main experiments.

\clearpage
\begingroup
\subsection{Generality}
\label{adx:generality}

\subsubsection{A Learned Selector}
\label{adx:learned-selector}

\textbf{Selector.}
To eliminate reliance on hand-crafted solvers (e.g., constraint propagation for Sudoku-Extreme, shortest-path search for Maze-Hard), we introduce a learned selector.
Implemented as a standalone Transformer encoder, it is trained once per task to recover full target grids from inputs with varying levels of randomly revealed hints, and is then frozen.
While \sysname is trained, the selector predicts value distributions over unassigned cells; cells with high-confidence predictions are dynamically selected as the derivable cells to supervise, replacing manual solver rules entirely.

\begin{figure}[!ht]
    
    \centering
    \begin{minipage}[t]{0.510\linewidth}
        \centering
        \includegraphics[width=\linewidth]{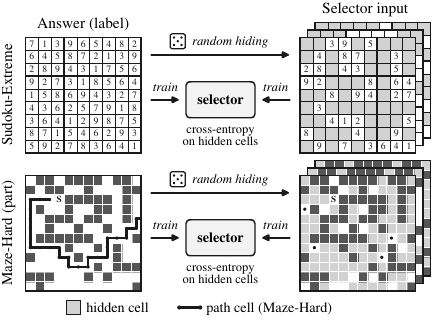}
        \caption{How the selector is trained.}
        \label{fig:selector-train}
    \end{minipage}\hfill
    \begin{minipage}[t]{0.443\linewidth}
        \centering
        \includegraphics[width=\linewidth]{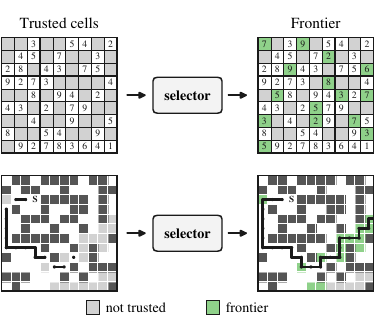}
        \caption{How the selector is applied.}
        \label{fig:selector-apply}
    \end{minipage}
\end{figure}

\textbf{Procedure.}
\emph{Selector pre-training.}
On Sudoku-Extreme, every puzzle has a unique solution, so the selector is trained directly on the training labels.
On Maze-Hard, a maze admits several shortest paths, so it is trained on a candidate pool: for each maze, the dataset label alongside consensus solutions proposed at least twice by three fully supervised TRMs across all 8 symmetries (rotations and reflections), without pre-filtering for path length or validity.

\emph{Focus set in \sysname.}
At each thinking step, the selector receives the current trusted cells, and the cells it fills in with probability at least $\gamma$ form the frontier.
On Sudoku-Extreme, the target is the training label, and the trusted cells are the correct cells with confidence at least $\tau$.
On Maze-Hard, the target is the candidate closest to TRM's confident cells, the trusted cells are those that match it with confidence at least $\tau$, and the frontier also includes the cells where candidates differ.
The selector only specifies where the loss is evaluated; its own predictions are never used as targets.

\textbf{Results.}
The selector outperforms TRM and is close to or matches \sysname.
This suggests that a learned selector offers a promising way towards general reasoning that is free of task-specific structure.

\begin{table}[H]
    
    \vspace{-8pt}
    \caption{Learned selector under \haltormax (standard deviations in parentheses).}
    \label{tab:selector-results}
    \centering
    \footnotesize
    \begin{tabular}{lccc}
        \toprule
         & \multicolumn{2}{c}{Sudoku-Extreme (exact match)} & Maze-Hard (valid shortest path) \\
        \cmidrule(lr){2-3} \cmidrule(lr){4-4}
        $(H, L)$ & $(2,4)$ & $(3,6)$ & $(1,2)$ \\
        \midrule
        TRM & 69.7\,{\scriptsize(1.3)} & 71.4\,{\scriptsize(2.2)} & 86.8\,{\scriptsize(2.7)} \\
        \sysname & 77.6\,{\scriptsize(1.8)} & 78.0\,{\scriptsize(2.0)} & 93.2\,{\scriptsize(1.9)} \\
        \midrule
        \sysname, learned selector & 74.5\,{\scriptsize(3.2)} & 79.1\,{\scriptsize(2.1)} & 91.3\,{\scriptsize(0.9)} \\
        $\Delta$ to TRM & $+4.8$ & $+7.7$ & $+4.5$ \\
        \bottomrule
    \end{tabular}
\end{table}

\begin{table}[H]
    
    \caption{Settings of the selector (top) and of its use in \sysname (bottom).}
    \label{tab:selector-settings}
    \centering
    \footnotesize
    \begin{tabular}{lcc}
        \toprule
         & Sudoku-Extreme & Maze-Hard \\
        \midrule
        Layers & \multicolumn{2}{c}{3} \\
        Hidden size & \multicolumn{2}{c}{256} \\
        Attention heads & \multicolumn{2}{c}{8} \\
        MLP expansion & \multicolumn{2}{c}{4} \\
        Normalization & \multicolumn{2}{c}{Pre-norm} \\
        Position embedding & \multicolumn{2}{c}{Learned} \\
        Parameters & 2.4M & 2.6M \\
        Hidden fraction & \multicolumn{2}{c}{$U(0.2, 1)$} \\
        Training steps & 20k & 8k \\
        Batch size & 1{,}024 & 256 \\
        \midrule
        Selector threshold $\gamma$ & \multicolumn{2}{c}{0.999} \\
        Trust threshold $\tau$ & \multicolumn{2}{c}{0.95} \\
        Non-focus weight $\lambda$ & \multicolumn{2}{c}{0} \\
        \bottomrule
    \end{tabular}
\end{table}

\subsubsection{Towards More General Settings}
\label{adx:general-setting}
Our principle may extend to settings where dense supervision can be assessed against the model's current state.
We see three promising directions in standard autoregressive LLMs or beyond:

\textbf{On-policy distillation.}
A teacher's dense feedback may exceed what the student can currently absorb.
Adaptive supervision could prioritize feedback within the student's reach.
Trust Region Policy Distillation~\citep{xie2026trustregionpolicydistillation} shares this motivation through its construction of a proximal teacher.

\textbf{Training of looped models.}
Models such as Ouro~\citep{zhu2026scalinglatentreasoninglooped} apply next-token prediction losses across recurrent depths.
Supervision could adapt to progress at each depth: earlier loops emphasize currently learnable tokens, while deeper loops incorporate harder targets, retaining full supervision at the final depth.

\textbf{Training of diffusion models.}
Supervision could adapt to which tokens are currently predictable during denoising.
For diffusion drafters such as DFlash~\citep{chen2026dflashblockdiffusion}, which use position-dependent loss weights, this suggests additionally adapting weights to the drafter's current predictions and agreement with the target model.
\endgroup

\clearpage
\section{Failed Experiments}
\label{adx:failed-experiments}

On ARC-AGI-1, TRM prepends a learned puzzle embedding to every input, with a separate embedding for each (task, augmentation) pair.
This large table lets the model heavily overfit the training set: training exact match is near 100\%, yet evaluation \passtwo remains under 40\%, even with heavy augmentation and majority voting.
Once nearly every training puzzle is solved, \sysname method has little left to select, since there is no room to grow.
To curb this overfitting, we let augmentations share an embedding, across rotations or across color permutations, but this hurt the baseline itself, lowering its accuracy or slowing its learning.
A natural direction for future work is to remove the puzzle embedding altogether, for example by conditioning the model on the demonstration pairs in context, so that the transformation is inferred rather than stored.

\end{document}